\PassOptionsToPackage{table}{xcolor}
\documentclass[manuscript,screen]{acmart}

\usepackage{multicol,multirow}
\usepackage{caption}
\usepackage{makecell}
\usepackage{bm}
\usepackage{natbib}
\usepackage{booktabs}
\usepackage{tabularx}
\usepackage{xcolor}
\usepackage{pgfplots}
\pgfplotsset{compat=1.18}
\usepgfplotslibrary{colormaps}
\usetikzlibrary{shapes.geometric}
\usepackage{wrapfig}

\definecolor{cStoch}{RGB}{120,120,120}   % stochastic / Gaussian (gray)
\definecolor{cDigA}{RGB}{31,119,180}     % digital A / FGSM (steel blue)
\definecolor{cDigB}{RGB}{214,39,40}      % digital B / APGD (brick red)
\definecolor{cPhys}{RGB}{255,127,14}     % physical attacks (orange)
\definecolor{cAlt}{RGB}{44,160,44}       % alternative / contrast (forest green)
\colorlet{cTableHi}{cPhys!18}            % table highlight matched to warm figure palette
\colorlet{cHeatLow}{cPhys!18}
\colorlet{cHeatMid}{cPhys!70}

\AtBeginDocument{%
  }

\newcommand{\cheng}[1]{\textcolor{black}{{#1}}}

\setcopyright{none}
\renewcommand\footnotetextcopyrightpermission[1]{}
\copyrightyear{2026}
\acmYear{2026}
\acmDOI{}
\acmJournal{TCPS}

\begin{document}

\title{CPS-Aware Robustness Evaluation of Camera Perception in Autonomous Driving}
% \titlenote{\cheng{A preliminary version of this article appeared in the 2025 IEEE/IFIP International Conference on Dependable Systems and Networks Workshops (DSN-W)~\cite{chen2025revisiting}.}}

\author{Cheng Chen}
\affiliation{%
  \institution{Louisiana State University}
  \city{Baton Rouge}
  \country{USA}}
\email{cchen72@lsu.edu}

% TODO before submission: verify whether the second "Cheng Chen" author is intended,
% and replace the placeholder email xx@lsu.edu with the final address if needed.

\author{Xiangwei Zhou}
\affiliation{%
  \institution{Louisiana State University}
  \city{Baton Rouge}
  \country{USA}}
% \email{xwzhou@lsu.edu}

\author{Xugui Zhou}
\affiliation{%
  \institution{Louisiana State University}
  \city{Baton Rouge}
  \country{USA}}
\email{xuguizhou@lsu.edu}

\renewcommand{\shortauthors}{Chen et al.}

\begin{abstract}
Camera-based perception in autonomous driving is a cyber-physical interface whose outputs are consumed by downstream planning and control.
\cheng{The relevance of a perception error to these consumers depends on its magnitude, direction, and operating context.
% yet existing conditioned diagnostics each address a single task or perturbation source, and applying them 
Although existing diagnostics characterize errors in specific settings,
it remains unclear how consistently defense gains persist across perception tasks, attacks, defenses, and environmental conditions, and where substantial residual errors concentrate within each task.}
\cheng{This paper presents an empirical robustness study of camera perception in autonomous driving from a cyber-physical systems (CPS) perspective, organized by reusable principles for selecting error diagnostics, conditioning variables, and baseline comparisons.}
\cheng{We apply them to traffic sign detection, lead vehicle distance estimation, and lane line prediction under stochastic, digital, and physical attacks and four defense families, using real driving data and weather-controlled simulation.}
\cheng{We report distance error by range bin, signed distance bias, lane error by prediction horizon, and interaction residuals for weather and attacks.}
\cheng{
% Under APGD on Comma2k19, distance MAE is 34.5~m in the $[0,20]$~m bin versus 9.3~m overall, and lateral lane error grows with prediction point index under every tested attack. In CARLA, fog combined with APGD or CAP yields distance errors 10.4~m and 11.5~m above the additive baseline.
Short-range distance MAE under APGD is 3.7 times the overall value, and fog combined with APGD or CAP produces distance errors beyond the additive baseline. Defense gains vary across attacks and operating conditions, while preprocessing and restoration can introduce systematic distance bias. 
These findings provide an empirical basis for comparing perception defenses by their residual error profiles and prioritizing operating conditions for downstream controller validation.
}
\end{abstract}

\begin{CCSXML}
<ccs2012>
 <concept>
  <concept_id>10010520.10010553.10010562</concept_id>
  <concept_desc>Computer systems organization~Embedded and cyber-physical systems</concept_desc>
  <concept_significance>500</concept_significance>
 </concept>
 <concept>
  <concept_id>10010147.10010257.10010258.10010259</concept_id>
  <concept_desc>Computing methodologies~Computer vision</concept_desc>
  <concept_significance>500</concept_significance>
 </concept>
 <concept>
  <concept_id>10002978.10003006.10003007</concept_id>
  <concept_desc>Security and privacy~Systems security</concept_desc>
  <concept_significance>300</concept_significance>
 </concept>
 <concept>
  <concept_id>10010147.10010257.10010293.10010294</concept_id>
  <concept_desc>Computing methodologies~Neural networks</concept_desc>
  <concept_significance>300</concept_significance>
 </concept>
</ccs2012>
\end{CCSXML}

\ccsdesc[500]{Computer systems organization~Embedded and cyber-physical systems}
\ccsdesc[500]{Computing methodologies~Computer vision}
\ccsdesc[300]{Security and privacy~Systems security}
\ccsdesc[300]{Computing methodologies~Neural networks}

\keywords{autonomous driving, perception robustness, adversarial attacks, adversarial defense, object detection, lane detection}

\maketitle

% =====================================================================
\section{Introduction}
\label{sec:intro}

Camera-based perception converts continuous physical road scenes into structured signals consumed by downstream planning and control in modern autonomous-driving systems~\cite{bojarski2016endtoend,chen2024endtoendautonomousdrivingchallenges,sawai2026gapattack}. Large-scale driving benchmarks and datasets likewise frame camera perception as a core interface for detection, tracking, segmentation, and motion-relevant scene understanding~\cite{geiger2012kitti,cordts2016cityscapes,caesar2020nuscenes,yu2020bdd100k,zhang2026early}. Traffic-sign detections define symbolic driving constraints, lead-vehicle distance estimates affect longitudinal safety margins, and lane-line predictions shape feasible lateral trajectories \cite{sato2021dirty,zhou2025runtime,chen2025safety,zhou2023hybrid}. These outputs directly influence vehicle behavior, making camera perception a cyber-physical interface rather than an isolated computer-vision component \cite{zhou2022Strategic,zhou2025runtime,zhou2022robustness}.

\cheng{Evaluating this interface requires error descriptions that reflect how perception outputs are used downstream.
Aggregate metrics such as mean average precision (mAP) and mean absolute error (MAE) summarize prediction performance, while conditioned diagnostics retain information about how errors vary across task-relevant settings.
Existing evaluations report errors by distance range and assess perception against driving-oriented measures such as lateral deviation~\cite{bertoni2019monoloco,guo2020genlanenet,sato2022drivingmetric}.
Interpreting these diagnostics in physical terms additionally requires assumptions about vehicle state and control, as illustrated by longitudinal safety models that incorporate vehicle speeds, response time, and acceleration and braking bounds~\cite{shalev2017rss}.}

\cheng{For robustness evaluation, prior studies examine perception failures under digital perturbations and physically constrained attacks~\cite{fgsm,rp2,drp,zhou2025runtime}, while corruption benchmarks characterize performance under weather, noise, and other image degradations~\cite{michaelis2019benchmarking,kong2023robodepth}.
Complementary work develops defenses that transform inputs or modify model training and inference~\cite{guo2018inputtransformations,madry2018towards,Jiang2020,zhu2023denoising_diffpir}.
However, evidence of improved performance in a particular setting does not by itself establish whether defense gains persist across attacks and weather conditions, or where substantial residual errors remain within each task.
These questions motivate comparing defense gains and residual error profiles across task-relevant operating conditions.}

\cheng{To address these questions, we conduct an empirical robustness study of camera perception in autonomous driving, guided by three reusable evaluation principles.
First, we select error diagnostics according to the semantics and downstream use of each perception output.
Second, we retain conditioning information such as reference distance, prediction point index, and weather when reporting errors.
Third, we compare results against explicit reference baselines and across the applicable attack, defense, and environment conditions.}

\cheng{We instantiate these principles for traffic-sign detection, lead-vehicle distance estimation, and lane-line prediction using task-specific metrics and conditioning variables.}
The evaluation covers Gaussian noise~\cite{hendrycks2019benchmarking,michaelis2019benchmarking}, digital attacks including FGSM and APGD~\cite{fgsm,apgd}, and physically constrained attacks including RP2, CAP, and DRP~\cite{rp2,zhou2025runtime,drp}.
Under a non-adaptive evaluation protocol, we compare test-time preprocessing~\cite{guo2018inputtransformations,xu2018featuresqueezing}, adversarial training~\cite{madry2018towards,tramer2018ensemble}, supervised adversarial contrastive learning~\cite{khosla2020supervised,Jiang2020,Wang2024}, and diffusion-based restoration~\cite{zhu2023denoising_diffpir}.
Experiments use the German Traffic Sign Recognition Benchmark (GTSRB)~\cite{gtsrb}, the German Traffic Sign Detection Benchmark (GTSDB)~\cite{gtsdb}, naturalistic driving video from Comma2k19~\cite{comma2k19}, and weather-controlled CARLA simulation~\cite{carlasim}, covering both real image data and controlled environmental variation.

\cheng{The results show that attack-induced distance deviations are largest at short reference ranges, while lane errors increase toward farther prediction points.
In the evaluated CARLA scenarios, fog combined with APGD or CAP produces distance deviations beyond the additive weather--attack baseline.
Defense gains vary across training and evaluation conditions, and preprocessing and restoration can introduce systematic distance bias.
Together, these findings characterize condition-dependent defense gains and residual error profiles, providing an empirical basis for selecting operating conditions for subsequent controller validation.}

The main contributions of this paper are summarized as follows.
\begin{itemize}
    \item \cheng{We organize robustness evaluation around three reusable principles that connect the downstream role of perception outputs to error diagnostics, conditioning variables, and baseline comparisons.}
    \item \cheng{We instantiate this procedure across three perception tasks, applicable noise and attack conditions, and four defense families using real image data and weather-controlled simulation under the protocol specified in Section~\ref{sec:setup}.}
    \item \cheng{We characterize condition-dependent defense gains and residual error patterns that identify cases for subsequent controller validation.}
\end{itemize}
\cheng{This article extends our preliminary workshop paper~\cite{chen2025revisiting}, which evaluated attacks and defenses for stop sign detection and lead vehicle distance estimation, and from which the Comma2k19 distance results are carried over.}
\cheng{New in this article are lane line prediction, traffic sign detection with multiple classes and a second detector, weather-controlled CARLA experiments, and the analysis organized by the three principles, including the interaction residual and the headway shift.}

% The remainder of the paper is organized as follows. Section~\ref{sec:related} reviews prior work and positions our contribution. Section~\ref{sec:threat_model} formalizes the cyber-physical interface, the perception-task taxonomy, and the attacker and defender models. Section~\ref{sec:methods} specifies the attack and defense suites. Section~\ref{sec:setup} reports models, datasets, and protocol. Section~\ref{sec:results} presents the empirical results. Sections~\ref{sec:discussion} through~\ref{sec:conclusion} discuss cyber-physical implications, threats to validity, and conclusions.

% =====================================================================
\section{Related Work}
\label{sec:related}

\textbf{Robust perception in autonomous driving.} Modern autonomous-driving perception stacks combine detection, segmentation, tracking, and continuous regression tasks under diverse operating conditions~\cite{zaidi2021surveymoderndeeplearning,chen2024endtoendautonomousdrivingchallenges}.
\cheng{KITTI, Cityscapes, nuScenes, and BDD100K provide datasets and evaluation protocols tailored to individual tasks in object detection and driving scene understanding~\cite{geiger2012kitti,cordts2016cityscapes,caesar2020nuscenes,yu2020bdd100k}.}
\cheng{Michaelis et al.~\cite{michaelis2019benchmarking} evaluate object detection across corruption types and severity levels using Pascal-C, COCO-C, and Cityscapes-C.}
\cheng{RoboDepth~\cite{kong2023robodepth} benchmarks depth estimation under 18 corruptions spanning weather and lighting, sensor failures and movement, and data processing anomalies.}
\cheng{MonoLoco~\cite{bertoni2019monoloco} reports pedestrian localization error by distance range, and Gen-LaneNet~\cite{guo2020genlanenet} separately reports geometric errors at near and far ranges for matched 3D lanes.}
\cheng{Sato and Chen~\cite{sato2022drivingmetric} introduce metrics based on simulated lateral deviation, measured end to end or per frame, for evaluating lane detection in a driving context.}

\textbf{Adversarial attacks on driving perception.} Existing attacks on autonomous-driving perception span stochastic, digital, and physical threat surfaces. Gradient-based attacks such as FGSM, PGD, and APGD optimize bounded pixel-space perturbations and expose first-order model sensitivity~\cite{fgsm,madry2018towards,apgd}. In autonomous-driving settings, such attacks have been demonstrated against classification, detection, segmentation, depth estimation, and lane prediction~\cite{xie2017dag,yan2025adversarialexamplesenvironmentperception}. A separate line of work studies physically realizable perturbations, including printable sign modifications, adversarial patches, and road-surface perturbations that remain effective across viewpoints and frames~\cite{kurakin2017physical,athalye2018synthesizing,brown2017adversarialpatch,rp2,drp,zhou2025runtime}. These attack families represent qualitatively different cyber-physical threat surfaces. Digital attacks model compromise of the camera feed or internal processing pipeline, whereas physical attacks model deployable roadside or vehicle-borne artifacts that persist across frames and viewpoints.

\begin{table*}[t]
\centering
\caption{\cheng{Key differences between prior evaluation metrics and those used in this study.}}
\label{tab:metric_comparison}
\footnotesize
\setlength{\tabcolsep}{3pt}
\renewcommand{\arraystretch}{1.12}
\begin{tabularx}{\textwidth}{@{}>{\raggedright\arraybackslash}p{0.12\textwidth}>{\raggedright\arraybackslash}p{0.32\textwidth}>{\raggedright\arraybackslash}p{0.22\textwidth}>{\raggedright\arraybackslash}X@{}}
\toprule
\cheng{\textbf{Aspect}} &
\cheng{\textbf{Prior metrics}} &
\cheng{\textbf{This study}} &
\cheng{\textbf{Key difference}} \\
\midrule
\cheng{Detection failures} &
\cheng{REAP~\cite{hingun2023reap}: False negative rate (FNR) and attack success rate (ASR).} &
\cheng{Sign miss rate.} &
\cheng{Shared FNR across attacks and defenses; ASR uses clean detections.} \\
\addlinespace
\cheng{Distance magnitude} &
\cheng{MonoLoco~\cite{bertoni2019monoloco}: Pedestrian localization error by distance range (ALE).} &
\cheng{Lead distance MAE by range.} &
\cheng{Distance profiles reveal attack and defense effects at close range.} \\
\addlinespace
\cheng{Distance direction} &
\cheng{MonoLoco (ALE) and RoboDepth (AbsRel)~\cite{bertoni2019monoloco,kong2023robodepth}: Error magnitudes.} &
\cheng{Signed distance bias by range.} &
\cheng{Distinguishes overestimation from underestimation under attacks and defenses.} \\
\addlinespace
\cheng{Lane geometry} &
\cheng{Gen-LaneNet~\cite{guo2020genlanenet}: Lateral and height errors at near and far ranges.} &
\cheng{Lateral MAE at each prediction point.} &
\cheng{Reveals error growth across prediction points, beyond two range summaries.} \\
\addlinespace
\cheng{Lane dynamics} &
\cheng{Sato and Chen~\cite{sato2022drivingmetric}: Maximum driving deviation (E2E-LD) and a proxy using one frame (PSLD).} &
\cheng{Lateral MAE by prediction point.} &
\cheng{Localizes lane prediction errors, complementing metrics of driving deviation.} \\
\addlinespace
\cheng{Environment and detection} &
\cheng{Michaelis et al.~\cite{michaelis2019benchmarking}: Mean performance under corruption (mPC) and retention relative to clean input (rPC).} &
\cheng{Interaction residual for lead distance under weather and attacks.} &
\cheng{Isolates excess error from joint weather and attack effects.} \\
\addlinespace
\cheng{Environment and depth} &
\cheng{RoboDepth~\cite{kong2023robodepth}: Error relative to a reference model (mCE) and retention relative to clean input (mRR).} &
\cheng{Interaction residual for lead distance under weather and attacks.} &
\cheng{Identifies joint errors above or below the additive baseline.} \\
\bottomrule
\end{tabularx}
\end{table*}

\textbf{Adversarial defenses.} Existing defenses for vision models span preprocessing, adversarial training, representation-level learning, and generative restoration.
\cheng{Methods based on input transformations apply operations such as blurring, randomization, or quantization to the input or use transformed predictions for adversarial detection~\cite{guo2018inputtransformations,xu2018featuresqueezing}.}
\cheng{Adversarial training optimizes task loss against adversarial examples generated within a specified perturbation set~\cite{madry2018towards}.}
\cheng{Ensemble adversarial training incorporates perturbations transferred from other models into training~\cite{tramer2018ensemble}.}
\cheng{Supervised contrastive learning uses labels to organize representation pairs~\cite{khosla2020supervised}, while adversarial contrastive learning incorporates perturbed views during representation training~\cite{Jiang2020}.}
\cheng{Purification based on diffusion applies generative models to adversarial inputs~\cite{nie2022diffpure}, while DiffPIR uses a diffusion prior for image restoration~\cite{zhu2023denoising_diffpir}.}
\cheng{In this study, these defense families are evaluated using detection scores and profiles of distance and lane errors, with transfer assessed under the stated non-adaptive protocol.}

% \cheng{Table~\ref{tab:metric_comparison} summarizes the key differences and diagnostic roles of prior metrics and those used in this study.}

\textbf{\cheng{Scope and positioning.}}
\cheng{As summarized in Table~\ref{tab:metric_comparison},
prior studies provide complementary diagnostics for localization, lane geometry, driving behavior, and robustness under corruptions.}
\cheng{Building on these diagnostics, this empirical study applies the shared principles in Section~\ref{sec:metrics} to analyze errors across perception tasks, attacks, defenses, and environments.}
\cheng{The task metrics instantiate these principles through distance error magnitude and direction by range, lane error by prediction point, and a standard additive interaction contrast for weather and attacks.}
\cheng{The evaluation examines the selected stochastic, digital, and physical attacks and four defense families under the task and environment conditions specified in Section~\ref{sec:setup}.}

% =====================================================================
\section{Cyber-Physical Setting and Threat Model}
\label{sec:threat_model}

\cheng{This section defines the scope of this study as an empirical evaluation of the camera-to-perception interface in an autonomous-driving CPS, describes how this perspective determines the evaluation design, and specifies the perception tasks and the attacker and defender models.}

\subsection{Camera Perception as a Cyber-Physical Interface}
\label{sec:cps_interface}

\cheng{An autonomous-driving system is a cyber-physical system in which a camera senses the physical road scene, a perception model converts each frame into structured outputs, and planning and control use those outputs to actuate the vehicle. This paper is an empirical evaluation of one interface in this loop, the camera-to-perception interface, which spans the path from the physical scene through image capture to the perception outputs passed to downstream driving functions.} The perception model is a deep neural network $f_{\theta}: \mathcal{X} \to \mathcal{Y}$ that maps each camera frame $x \in \mathcal{X}$ to a structured output $y \in \mathcal{Y}$.

\begin{figure}[t]
    \centering
    \includegraphics[width=0.9\linewidth]{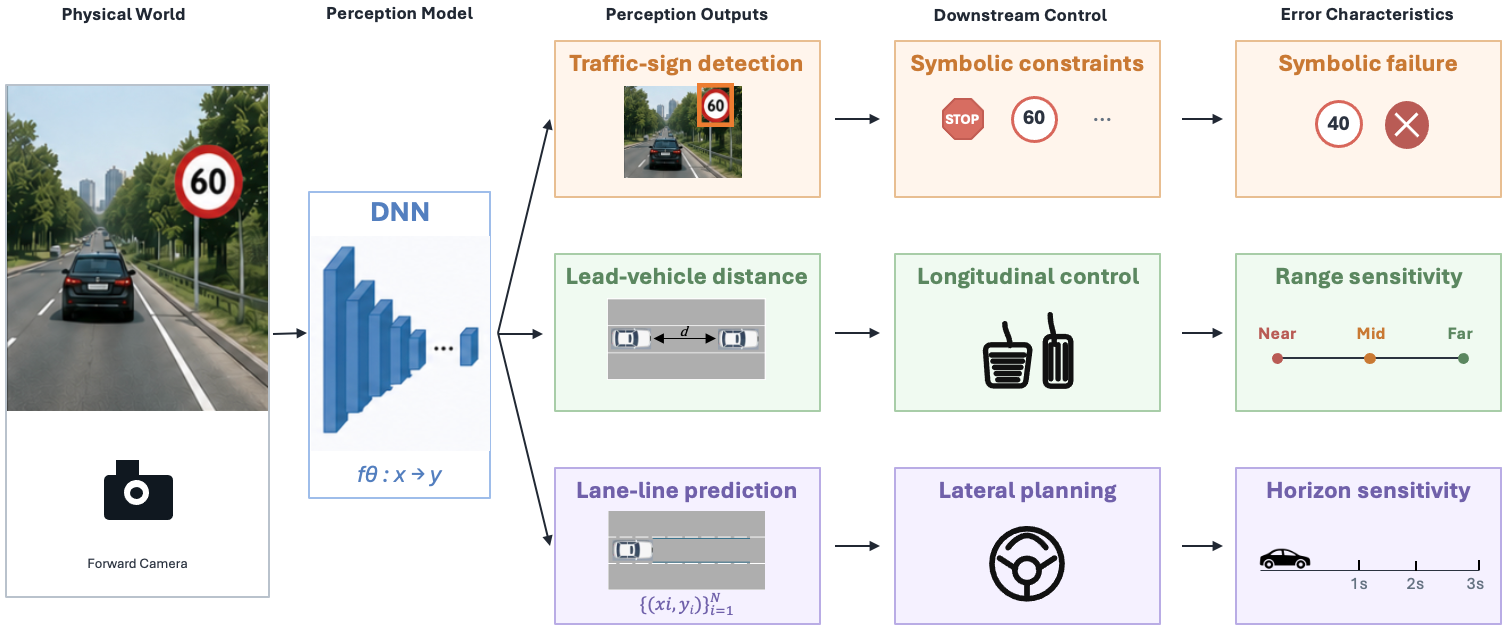}
    \caption{Camera perception as a cyber-physical interface in autonomous driving. \cheng{The perception model maps camera input to three task outputs consumed by distinct downstream planning and control functions, with errors described by diagnostics specific to each task.}}
    \label{fig:cps_interface}
    \vspace{-1em}
\end{figure}

As illustrated in Fig.~\ref{fig:cps_interface}, the cyber-physical coupling arises from how perception outputs are consumed downstream. Traffic-sign detections define symbolic driving constraints such as speed limits and right-of-way. Lead-vehicle distance estimates affect longitudinal control decisions including braking and headway. Lane-line predictions shape lateral planning trajectories over future horizons. Perception errors therefore propagate beyond image-level accuracy degradation and can influence downstream vehicle behavior. \cheng{This coupling determines three design decisions in our evaluation.}

\cheng{The first consequence (C1) is that output semantics determine how perception errors enter downstream decisions.}
\cheng{A missed sign affects the availability of a discrete driving constraint, whereas distance and lane errors alter continuous geometric estimates.}
\cheng{The second consequence (C2) is that control context is needed to interpret an error.}
\cheng{In RSS, the safe longitudinal distance depends on both vehicles' speeds, response time, and acceleration and braking bounds~\cite{shalev2017rss}.}
\cheng{For lane detection, Sato and Chen~\cite{sato2022drivingmetric} evaluate lateral driving deviation using metrics tied to a downstream controller.}
\cheng{These formulations motivate examining perception errors by range, direction, and prediction point.}
\cheng{The third consequence (C3) is that the stage at which a disturbance enters the interface, before or after image formation, determines the attack setup and the environment conditions.}
\cheng{Stochastic noise and digital attacks act on the captured image, corresponding to sensor noise or a compromised camera feed, and are bounded in pixel space.}
\cheng{Physical attacks and weather act on the scene before image capture.}
\cheng{A physical perturbation is confined to a sign, vehicle, or road surface and evaluated under the corresponding scene and viewpoint transformations~\cite{rp2,zhou2025runtime,drp}.}
\cheng{Weather and lighting alter the image formed from the whole scene, so the two regression tasks are evaluated under normal, night, backlight, fog, and rain conditions in CARLA, with the interaction residual of Eq.~\eqref{eq:nonadditivity} reported alongside the errors under weather alone and attack alone.}
\cheng{C1 and C2 thus determine the reported diagnostics (Table~\ref{tab:task_taxonomy}), and C3 determines the attack suite (Table~\ref{tab:attacker_model}) and the environment conditions (Section~\ref{sec:setup}).}

\cheng{\textbf{System boundary of this study.} The system under evaluation ends at the output of the perception model. We vary the attack, the environmental condition, and the defense, and we report the aggregate metrics and task-stratified diagnostics in Table~\ref{tab:task_taxonomy} together with the interaction residual for weather and attacks. The study contains no closed-loop simulation and makes no stability or safety claim about the vehicle. The only control-side element is the reference spacing policy in Section~\ref{sec:metrics}, which is used to express distance bias as a headway shift. Relating the measured errors to driving outcomes requires a specified controller and is left to closed-loop studies (Section~\ref{sec:discussion}).}

\subsection{Perception Tasks and Output Taxonomy}
\label{sec:tasks}

Three perception tasks are studied that span the principal output structures of forward-camera autonomous-driving perception stacks. Table~\ref{tab:task_taxonomy} summarizes their structure, the standard metric, and the task-stratified diagnostic we additionally report.

\begin{table}[t]
\centering
\caption{Perception tasks studied in this paper, organized by output type and evaluation diagnostic.}
\label{tab:task_taxonomy}
\small
\setlength{\tabcolsep}{4pt}
\resizebox{0.9\columnwidth}{!}{%
\begin{tabular}{@{}lllll@{}}
\toprule
\textbf{Task} & \textbf{Output type} & \textbf{Output structure} & \textbf{Standard metric} & \textbf{Task-stratified diagnostic} \\
\midrule
Traffic-sign detection
  & Discrete symbolic
  & Bounding box and class label
  & mAP@50, recall
  & Sign miss rate, recall drop \\
Lead-vehicle distance
  & Continuous scalar
  & Relative distance value
  & MAE
  & Range-binned MAE, signed bias \\
Lane-line prediction
  & Continuous geometric
  & Lane polyline
  & Lateral MAE
  & Horizon-stratified lateral MAE \\
\bottomrule
\end{tabular}
}
\vspace{-1em}
\end{table}

\cheng{The taxonomy groups the tasks by the type of output passed to downstream driving functions and by the diagnostic used to describe its errors. For detection, the error is discrete, since an annotated sign is either detected with the correct class or it is not, and the corresponding diagnostic is the miss rate. For the two regression tasks, the error is continuous and can vary over the output domain. Following C2 in Section~\ref{sec:cps_interface}, we report distance error by range bin, since the same absolute error is a larger fraction of the reference distance at short range than at long range. We report lane-line error by prediction point, since each point corresponds to a different look-ahead distance and a single average does not indicate where along the predicted line the error occurs. These profiles are reported alongside the aggregate metrics in Section~\ref{sec:results}. Relating them to vehicle behavior requires a specified controller and is outside the system boundary of Section~\ref{sec:cps_interface}.}

\subsection{Attack Model}
\label{sec:attacker}

An attacker $\mathcal{A}$ is specified by four dimensions, namely knowledge of the perception model, capability to alter the camera input, objective expressed as a task-specific loss, and realizability in a physical autonomous-driving deployment, following the distinction between digital adversarial examples and attacks that survive camera capture or physical transformations~\cite{szegedy2014intriguing,kurakin2017physical,athalye2018synthesizing,brown2017adversarialpatch}. Table~\ref{tab:attacker_model} organizes the attacks evaluated in this paper along these dimensions and groups them into three families that correspond to qualitatively different cyber-physical threat surfaces.

\begin{table}[t]
\centering
\caption{Attack families represent distinct cyber-physical threat surfaces.}
\label{tab:attacker_model}
\small
\renewcommand{\arraystretch}{1.05}
\begin{tabular}{@{}p{2.4cm}p{3.3cm}p{3.5cm}p{4.5cm}@{}}
\toprule
\textbf{Dimension} & \textbf{Stochastic} & \textbf{Digital white-box} & \textbf{Physical, scene-constrained} \\
\midrule
Knowledge
  & None
  & Full model and gradients
  & Scene access, optionally model gradients \\ [0.25em]
Capability
  & Per-pixel additive noise
  & Modify any pixel within an $\ell_\infty$ $\varepsilon$-ball
  & Place an artifact within a localized mask \\
Optimization
  & Sampled from $\mathcal{N}(0,\sigma^{2})$
  & Iterate gradient sign or step against task loss
  & Optimize artifact under print and viewpoint constraints \\[0.25em]
Temporal coherence
  & i.i.d.\ per frame
  & Per frame, untracked
  & Persistent across frames and viewpoints \\ [0.25em]
CPS realizability
  & Sensor noise, weather analog
  & Compromise of camera feed
  & Roadside, vehicle-borne physical artifact \\[0.25em]
Instances
  & Gaussian noise
  & FGSM, APGD
  & RP2, CAP-Attack, DRP \\
\bottomrule
\end{tabular}
\vspace{-2em}
\end{table}

\textbf{Threat families.} The evaluated attacks span stochastic, digital, and physical threat families that represent distinct cyber-physical attack surfaces rather than progressively stronger variants of the same attack. Stochastic perturbations such as Gaussian noise model non-adaptive corruption arising from sensor noise, weather, or imaging artifacts~\cite{hendrycks2019benchmarking,michaelis2019benchmarking}. Digital white-box attacks such as FGSM and APGD evaluate first-order model sensitivity under bounded pixel perturbation~\cite{fgsm,madry2018towards,apgd}. Physical attacks such as RP2, CAP-Attack, and DRP constrain perturbations to localized, physically realizable regions that remain effective across viewpoints and frames~\cite{kurakin2017physical,athalye2018synthesizing,brown2017adversarialpatch,rp2,drp}.
\cheng{The physical attack formulations specify spatial masks and scene transformations, while the digital attacks considered here use bounded perturbations in pixel space.}

\textbf{Attack objective.} For a model $f_\theta$ and a perturbation $\delta$ confined to an admissible set $\mathcal{S}$, the attacker solves a task-specific objective,
\begin{equation}
\delta^{\star} = \arg\max_{\delta \in \mathcal{S}}\; \mathcal{L}_{\text{task}}\bigl(f_{\theta}(x + \delta),\, y\bigr),
\label{eq:attack_obj}
\end{equation}
where $\mathcal{L}_{\text{task}}$ is the detection, distance-regression, or lane-regression loss depending on the perception output evaluated. For physical attacks, $\mathcal{S}$ further restricts $\delta$ to a spatial mask and incorporates an expectation over a transformation distribution $T$ that enforces viewpoint and scale invariance. Per-attack instantiations of $\mathcal{S}$, the optimization procedure, and budget hyperparameters are specified in Section~\ref{sec:methods}.

\textbf{Out-of-scope threat surfaces.} We do not evaluate attacks on non-camera modalities such as LiDAR, radar, or GPS spoofing, attacks targeting planning or control directly, denial-of-service attacks on the in-vehicle network, or fully adaptive attacks that jointly optimize against each evaluated defense. The first three are orthogonal to the perception-robustness question, and the fourth is an important limitation. Accordingly, defense results in this paper should be interpreted as non-adaptive defense evaluations under the stated protocol, not as certified or fully adaptive robustness claims.

\subsection{Defense Model}
\label{sec:defender}

A defender $\mathcal{D}$ is specified by where in the perception pipeline the defense intervenes, what training-time access it requires, what threat-model assumption it implicitly makes, and what runtime cost it imposes. Table~\ref{tab:defender_model} maps the four defense families evaluated in this paper onto these dimensions.

\begin{table}[t]
\centering
\caption{Defender model. The four defense families differ in pipeline access, threat-model assumption, and runtime cost. This structure is used in Section~\ref{sec:rq3} to interpret cross-attack and cross-environment transfer.}
\label{tab:defender_model}
\small
\setlength{\tabcolsep}{3.5pt}
\renewcommand{\arraystretch}{1.05}
\begin{tabular}{@{}p{2.6cm}p{2.6cm}p{2.6cm}p{2.6cm}p{2.6cm}@{}}
\toprule
\textbf{Dimension} & \textbf{Test-time preprocessing} & \textbf{Adversarial training} & \textbf{Supervised adversarial contrastive} & \textbf{Generative restoration} \\
\midrule
Pipeline stage
  & Frame input
  & Training pipeline
  & Training pipeline and encoder
  & Frame input \\
Retraining required
  & No
  & Yes
  & Yes
  & No \\
Implicit threat assumption
  & Perturbation has high-frequency or low-amplitude signature
  & Training-time attack matches deployment-time attack
  & Adversarial variants share semantic class with clean inputs
  & Corruption lies off the natural-image manifold \\
Inference cost
  & Low, per-frame transform
  & None at inference
  & None at inference
  & High, iterative reverse diffusion \\
\cheng{Output effects examined}
  & \cheng{Distance bias and changes in lane error}
  & \cheng{Clean and perturbed task errors}
  & \cheng{Clean and perturbed task errors}
  & \cheng{Distance bias and changes in lane error} \\
Instances in this paper
  & Median blur, randomization, bit-depth reduction
  & PGD-style min-max retraining
  & Supervised contrastive learning (SCL) with adversarial positives
  & DiffPIR \\
\bottomrule
\end{tabular}
\end{table}

\textbf{Why these four families.}
\cheng{The four families cover input transformations, adversarial task training, contrastive representation learning, and generative restoration.}
\cheng{Preprocessing at test time applies an input transformation without retraining the perception model~\cite{guo2018inputtransformations,xu2018featuresqueezing}.}
\cheng{Adversarial training optimizes the task loss over a specified perturbation set~\cite{madry2018towards}.}
\cheng{The supervised adversarial contrastive configuration used here encourages clean and adversarial representations to remain close through an additional training objective.}
\cheng{Generative restoration uses a learned diffusion prior in the reconstruction procedure~\cite{zhu2023denoising_diffpir}.}
\cheng{Section~\ref{sec:results} tests how these interventions affect detection accuracy and distance and lane geometry across the evaluated attack families and weather conditions.}

\textbf{Defender objective.} For a perturbation set $\mathcal{S}$ and a transformation $g$ that represents the chosen defense (a preprocessing operator, a retrained model, or a restoration operator), the defender minimizes the worst-case task loss,
\begin{equation}
\min_{g \in \mathcal{G}}\; \mathbb{E}_{(x,y)\sim\mathcal{D}}\Bigl[\,\max_{\delta \in \mathcal{S}}\; \mathcal{L}_{\text{task}}\bigl(g(x + \delta),\, y\bigr)\Bigr].
\label{eq:defense_obj}
\end{equation}
\cheng{Section~\ref{sec:rq3} compares the defense configurations empirically across attack families and environment conditions.}

\textbf{Out-of-scope defenses.} \cheng{Certified defenses, including randomized smoothing~\cite{cohen2019certified}, are outside the empirical defense comparison in this study.} Sensor-fusion defenses that rely on a second modality, runtime monitors that reject inputs without producing a prediction, and planner-level or controller-level fallback strategies are also outside the scope of perception-side defense evaluation. These are important complements that we discuss as future work in Section~\ref{sec:discussion}.

\subsection{Research Questions}
\label{sec:rqs}

Given the cyber-physical interface in Section~\ref{sec:cps_interface}, the task taxonomy in Section~\ref{sec:tasks}, and the attacker and defender models in Sections~\ref{sec:attacker} and~\ref{sec:defender}, the rest of the paper addresses three research questions (RQs). RQ1 asks how adversarial degradation manifests across discrete-detection and continuous-regression outputs, and where in the input or output domain (range, horizon, scene type) it concentrates. RQ2 asks how naturalistic distribution shift and adverse weather modulate adversarial degradation, and whether environment and attack effects are additive or interact. RQ3 asks which defense mechanisms transfer across attack families and environments, and which are specialized to the threat model used during their training. The threat-model dimensions introduced above are reused as the axes of analysis in each question. Attacks are grouped by family (stochastic, digital, physical), defenses are grouped by mechanism, and metrics are reported using task-stratified diagnostics in addition to image-level averages.

% =====================================================================
\section{Attack and Defense Suites}
\label{sec:methods}

This section instantiates the attacker and defender models from Section~\ref{sec:threat_model} into the specific attack and defense methods used in our experiments. Each method is described compactly with its threat-model role and principal hyperparameters. Full per-method derivations and the complete hyperparameter table are deferred to Appendix~\ref{app:hyperparams}.

\textbf{Notation.} Let $x \in [0,1]^{H \times W \times 3}$ denote a clean input frame, $\delta$ a perturbation with admissible set $\mathcal{S}$, $f_\theta$ the perception model with parameters $\theta$, $y$ the ground-truth label or target, and $\mathcal{L}_{\text{task}}$ the task-specific loss as defined in Eq.~\eqref{eq:attack_obj}. For physical attacks we additionally use a transformation distribution $T$ over rotation, scale, illumination, and projection.

\subsection{Attack Suite}
\label{sec:attack_suite}

The three threat families of Table~\ref{tab:attacker_model} are instantiated with six attacks.

\textbf{Gaussian noise \cite{hendrycks2019benchmarking} (stochastic).} A non-adaptive baseline that adds independent and identically distributed pixel noise $\delta \sim \mathcal{N}(0, \sigma^{2})$ to the clean frame, following the broader corruption-robustness evaluation practice used by ImageNet-C and corrupted object-detection benchmarks~\cite{hendrycks2019benchmarking,michaelis2019benchmarking}. Gaussian noise is task-agnostic and serves to separate degradation due to stochastic distribution shift from degradation due to gradient-aligned perturbation. The standard deviation $\sigma$ is matched to the digital-attack budget where applicable.

\textbf{FGSM \cite{fgsm} (digital white-box).} A single-step gradient-sign attack in which $\delta = \varepsilon \cdot \mathrm{sign}\bigl(\nabla_{x} \mathcal{L}_{\text{task}}(f_\theta(x), y)\bigr)$, projected to $\|\delta\|_\infty \le \varepsilon$. FGSM is computationally cheap and acts as a lower-bound first-order adversary, more useful as a sensitivity probe than as a worst-case test.

\textbf{APGD \cite{apgd} (digital white-box).} An iterative variant of PGD~\cite{madry2018towards,apgd} with adaptive step-size scheduling and a Difference-of-Logits-Ratio (DLR) loss option that mitigates gradient masking. The update rule is $x_{t+1} = \Pi_{\mathcal{B}_\varepsilon(x)}\bigl(x_t + \alpha_t\,\mathrm{sign}(\nabla_{x_t}\mathcal{L}_{\text{task}}(f_\theta(x_t), y))\bigr)$, where $\Pi$ projects onto the $\ell_\infty$ $\varepsilon$-ball and $\alpha_t$ is adapted from the optimization trajectory. APGD is the strongest iterative digital stress test in our evaluated suite, not a claim of exhaustive worst-case robustness.

\textbf{RP2 \cite{rp2} (physical, traffic-sign).} The Robust Physical Perturbations attack restricts $\delta$ to a printable mask attached to a traffic-sign surface and optimizes $\min_{\delta} \mathbb{E}_{t \sim T}[\mathcal{L}_{\text{task}}(f_\theta(t(x+\delta)), y)] + \lambda\,\mathcal{C}(\delta)$, where $\mathcal{C}$ enforces printable colors and the mask shape, and $T$ samples viewpoint, scale, and illumination transformations. RP2 models a roadside attacker who modifies a real sign in situ.

\textbf{CAP \cite{zhou2025runtime} (physical, scene-constrained).} The Context-Aware Patch Attack restricts $\delta$ to semantically meaningful regions of the driving scene (the road area or a target vehicle) and optimizes a regression-error objective with a perceptibility regularizer over the relative-distance set $RD_t$, $\min_{\Delta_t}\sum_{d \in RD_t} -\nabla g(d, \theta) + \lambda \|\Delta_t\|_p$. CAP targets continuous regression outputs (distance) and produces patches that remain visually plausible.

\textbf{DRP \cite{drp} (physical, road-surface).} The Dirty Road Patch attack renders a textured patch on the road surface in bird's-eye view and reprojects it into camera frames, using a vehicle-motion model for cross-frame consistency. The optimization $\min_{P} f(X^a_1, \ldots, X^a_T)$ encourages the predicted lane to bend laterally. Constraints on color, brightness, and area keep the patch visually plausible. DRP is the closest analog to a deployable lane-attack threat.

% \begin{table}[h]
% \centering
% \caption{Attack suite at a glance. The $\varepsilon$ values are reported in pixel units on $[0,255]$ and converted to the $[0,1]$ scale at runtime.}
% \label{tab:attack_summary}
% \small
% \setlength{\tabcolsep}{4pt}
% \begin{tabular}{@{}llllc@{}}
% \toprule
% \textbf{Attack} & \textbf{Family} & \textbf{Constraint} & \textbf{Target task} & \textbf{Budget, steps} \\
% \midrule
% Gaussian        & Stochastic        & $\sigma$ (pixel)           & all                          & $\sigma{=}8$ \\
% FGSM            & Digital WB        & $\ell_\infty \le \varepsilon$ & all                       & $\varepsilon{=}8$, 1 step \\
% APGD        & Digital WB        & $\ell_\infty \le \varepsilon$ & all                       & $\varepsilon{=}8$, 20 steps \\
% RP2             & Physical          & sign-region mask           & traffic-sign detection       & 1000 iterations \\
% CAP-Attack      & Physical          & semantic region mask       & lead-distance regression     & 200 iterations per segment \\
% DRP             & Physical          & road-surface mask          & lane-line regression         & 500 iterations \\
% \bottomrule
% \end{tabular}
% \end{table}

\subsection{Defense Suite}
\label{sec:defense_suite}

The four defense families of Table~\ref{tab:defender_model} are instantiated as follows.

\textbf{Test-time preprocessing.} A preprocessing defense applies a fixed operator $g$ to incoming frames before $f_\theta$, following input-transformation and feature-squeezing defenses that reduce the effective perturbation space~\cite{guo2018inputtransformations,xu2018featuresqueezing}. We evaluate three operators with distinct mechanisms. First, median blurring replaces each pixel with the median of its $(2r+1) \times (2r+1)$ spatial neighborhood, channel-wise, for kernel size $k = 2r+1$. Median filtering attenuates impulse-like and high-frequency artifacts while preserving sharp edges better than linear smoothing, but it can erase fine sign and lane details. Second, randomization is a stochastic input transformation that resizes and pads each frame with random parameters before inference, breaking the determinism that gradient attacks rely on. Third, bit-depth reduction quantizes pixel intensities from 8-bit to $b$-bit, mapping nearby intensity values to a single discrete level and suppressing low-amplitude perturbations at the cost of fine-grained color information.

\textbf{Adversarial training.} We solve the standard robust-optimization min-max problem of Eq.~\eqref{eq:defense_obj}, following adversarial-training formulations for first-order and transfer attacks~\cite{madry2018towards,tramer2018ensemble}. The inner maximization is approximated by the attack families applicable to each task: \{Gaussian, FGSM, APGD, RP2\} for sign detection, \{Gaussian, FGSM, APGD, CAP\} for distance regression, and \{Gaussian, FGSM, APGD, DRP\} for lane-line regression. This produces four trained models per task, and each model is evaluated under all four task-specific attack families to expose matched-attack versus cross-attack transfer.

\textbf{Supervised adversarial contrastive training.} A supervised contrastive loss with adversarial positives is added to the standard task loss, extending supervised contrastive representation learning to paired clean--adversarial examples~\cite{khosla2020supervised,Jiang2020,Wang2024}. Given a batch $\{(x_i, y_i)\}$ and adversarial variants $x_i^{\text{adv}}$, the encoder is trained with
\begin{equation}
\mathcal{L}_{\text{total}} = \beta \mathcal{L}_{\text{task}} + \alpha \mathcal{L}_{\text{SCL}} + \lambda \bigl(1-\mathrm{sim}(z_i, z_i^{\text{adv}})\bigr),
\label{eq:scl_total}
\end{equation}
where $\mathcal{L}_{\text{SCL}}$ is the supervised contrastive loss with same-class positives, $\mathcal{L}_{\text{task}}$ is the standard task loss for detection or regression, and the final term encourages the adversarial embedding to remain close to its clean counterpart. As with adversarial training, one model is trained for each applicable inner-attack family for the corresponding task.

\textbf{Diffusion-based restoration (DiffPIR).} A test-time generative defense~\cite{ho2020ddpm,song2021score_sde,nie2022diffpure,zhu2023denoising_diffpir} that uses a pretrained unconditional diffusion model as an image prior. Restoration alternates a small number of reverse-diffusion denoising steps with a measurement-consistency proximal step that pulls the estimate toward the observed (perturbed) input. The output is a clean-manifold image passed to $f_\theta$ unchanged. We use the public DiffPIR configuration with $T = 100$ diffusion steps and the $\rho_t$ schedule from the original paper.

\subsection{Metric Definitions}
\label{sec:metrics}

\cheng{The three principles in Section~\ref{sec:intro} define the evaluation procedure.}
\cheng{First, identify the output consumed downstream and select an error description consistent with its semantics, such as a missed detection, a distance bias, or a lateral deviation.}
\cheng{Second, choose conditioning variables that retain relevant physical or output context, such as reference distance, prediction point, or weather.}
\cheng{Third, compare errors against clean baselines and across the applicable attack, defense, and environment conditions.}
\cheng{Error functions, conditioning variables, and partition boundaries are configured for each task, while these analysis steps are reused.}

\cheng{The following metrics describe prediction errors at the perception interface introduced in Section~\ref{sec:tasks}.
For traffic-sign detection we report mAP@50 and recall, and interpret $1-\mathrm{recall}$ as a sign-level miss rate because missed signs remove symbolic constraints from downstream driving logic. The range-binned distance error is computed as follows. For each frame $t$, let $\hat d_t^{\,c}$ denote the lead-vehicle distance predicted from the clean image and $\hat d_t$ the distance predicted from the perturbed or defended image. The frame is assigned to a bin $B \in \{[0,20),[20,40),[40,60),[60,80)\}$~m by $\hat d_t^{\,c}$, which we call the reference distance, and we report $\mathrm{MAE}_B = \frac{1}{|B|}\sum_{t \in B}|\hat d_t - \hat d_t^{\,c}|$. We additionally report signed bias $\mathrm{Bias}_B = \frac{1}{|B|}\sum_{t \in B}(\hat d_t - \hat d_t^{\,c})$, where a positive value denotes a predicted distance larger than the clean prediction. $\hat d_t^{\,c}$ is the prediction of the original model on the clean image. The horizon-stratified lateral error is computed by sampling lane-line predictions at fixed prediction-point indices $i = 1, \ldots, H$ and reporting the per-index lateral MAE $\mathrm{MAE}_i = \frac{1}{N}\sum_{n}|\hat y_{n,i} - y_{n,i}|$, aggregated into near, mid, and far horizons.}

\cheng{\textbf{Headway shift.} To express the signed bias in the unit used by a longitudinal controller, we adopt a reference spacing policy. Let $d$ be the true gap to the lead vehicle, $v$ the ego speed, and $v_\ell$ the lead speed, with $\dot d = v_\ell - v$ and $\dot v = a$. A constant time-headway controller commands
\begin{equation}
a = k_p\,(\hat d - d_0 - \tau v) + k_v\,(v_\ell - v),
\label{eq:cth}
\end{equation}
where $\hat d$ is the perceived gap, $d_0$ is the standstill gap, $\tau$ is the commanded time headway, and $k_p, k_v > 0$. We write $\hat d = \hat d^{\,c} + b$, where $\hat d^{\,c}$ is the gap perceived from the clean image and $b$ is the deviation caused by the attack or defense, measured by $\mathrm{Bias}_B$. At steady state ($v = v_\ell$, $a = 0$) the perceived gap equals $d_0 + \tau v$. With clean input this gives $\hat d^{\,c} = d_0 + \tau v$, and with perturbed or defended input it gives $\hat d^{\,c} = d_0 + \tau v - b$. Let $d^\star_c$ and $d^\star$ denote the true gap in these two steady states. Assuming that the error of the clean prediction is the same at both, $d^\star - d^\star_c = -b$. We define the time headway as $h = d/v$, which differs from the commanded headway $\tau$. With $e_c$ denoting the error of the clean prediction, $h^\star_c = d_0/v + \tau - e_c/v$ and $h^\star = h^\star_c - b/v$, so the change of the steady-state headway relative to the steady state reached with clean input is
\begin{equation}
\Delta h_B(v) = h^\star - h^\star_c = -\,\mathrm{Bias}_B / v .
\label{eq:headway_shift}
\end{equation}
The shift is independent of $k_p$, $k_v$, $d_0$, and $\tau$, and it holds for any controller that regulates the perceived gap to $d_0 + \tau v$. It is a steady-state quantity evaluated with the mean bias of the bin in which the vehicle operates, not a simulation result.}
% =====================================================================
\section{Experimental Setup}
\label{sec:setup}

\cheng{We evaluate three perception tasks (traffic-sign detection, lead-distance regression, lane-line regression) using three model architectures, four datasets, and the attack and defense suites of Section~\ref{sec:methods}. Attack and defense families are compared within each task, model, dataset, and environment setting. An additional comparison varies YOLOv8 model size on GTSDB.} The dependent variables are the CV metrics (mAP@50, MAE) and the task-stratified diagnostics defined in Section~\ref{sec:metrics}.

\textbf{Models.} \cheng{We evaluate three model architectures. You Only Look Once version 8 (YOLOv8)~\cite{ultralytics2023yolov8} is a single-stage anchor-free detector. YOLOv8n is used in the main attack and defense comparisons, and YOLOv8s, YOLOv8m, and YOLOv8l are additionally evaluated on GTSDB to examine how attack effects vary with model size (Table~\ref{tab:yolo_size}). }Faster Region-based Convolutional Neural Network (Faster R-CNN)~\cite{ren2015fasterrcnn} is a two-stage region-proposal detector used as an accuracy-oriented baseline. OpenPilot Supercombo~\cite{openpilot} is the multi-task forward-camera network of the open-source OpenPilot advanced driver-assistance system (ADAS) stack, used for both lead-distance regression and lane-line prediction.

\textbf{Datasets.} Four datasets are used, selected to span sign-centric recognition, full-frame traffic-sign detection, naturalistic driving video, and simulation-controlled weather; this complements the broader driving-benchmark landscape represented by KITTI, Cityscapes, nuScenes, and BDD100K~\cite{geiger2012kitti,cordts2016cityscapes,caesar2020nuscenes,yu2020bdd100k}. GTSRB~\cite{gtsrb} provides cropped traffic-sign images and is used as a sign-centric diagnostic setting rather than as a full-scene detection benchmark. For detector-style metrics on GTSRB, the cropped sign extent is treated as the object region, so GTSRB--GTSDB comparisons should be read as comparisons across evaluation regimes rather than as a controlled estimate of domain shift. GTSDB~\cite{gtsdb} provides full driving frames annotated for sign detection, used for naturalistic-scene evaluation. Comma2k19~\cite{comma2k19} provides forward-camera real driving video used for Supercombo regression evaluation under real-world distribution. CARLA~\cite{carlasim} provides simulated driving used to control weather and lighting (normal, night, backlight, fog, rain) for environment-attack analysis.

\textbf{Protocol.} For detection, models are trained on the standard GTSRB and GTSDB train splits and evaluated on held-out test data. For regression, Supercombo is treated as a fixed pretrained model unless explicitly retrained for an adversarial-training or contrastive condition. Distance and lane errors are computed against the reference annotations available in the corresponding evaluation pipeline. All attacks are run on the test split, and models use the original publications' image resolution and preprocessing. Per-attack and per-defense hyperparameters are listed in Appendix~\ref{app:hyperparams}. Where multiple seeds are used, we report the mean. Otherwise we report a single-run point estimate, and we use those single-run values as descriptive evidence rather than statistical estimates. This reporting boundary is revisited in Section~\ref{sec:tov}.

\textbf{Metrics used in the analysis.} Beyond standard precision, recall, and mAP@50 for detection, we report range-binned MAE and signed bias for distance regression, and horizon-stratified lateral MAE for lane-line regression, all defined in Section~\ref{sec:metrics}. For the environment-interaction analysis, we additionally report the non-additivity residual,
\begin{equation}
R(w, a) \;=\; E(w, a) - E(w,\text{clean}) - E(\text{normal},a) + E(\text{normal},\text{clean}),
\label{eq:nonadditivity}
\end{equation}
where $E(w, a)$ is the observed task error under weather $w$ and attack $a$, $E(w,\text{clean})$ is the weather-only error, $E(\text{normal},a)$ is the attack-only error under normal weather, and $E(\text{normal},\text{clean})$ is the normal-weather clean baseline. \cheng{In our distance-error table this baseline is 0 by construction, because errors are measured against the clean prediction under normal weather, but it is retained in the formula to make the difference-in-differences definition explicit.} A positive $R$ indicates degradation beyond the additive baseline. A residual close to zero indicates approximately additive stressors. \cheng{A negative $R$ indicates error below the additive baseline.} We use $R$ as a descriptive measure of non-additive environment-attack interaction, not as a statistical significance test.

% =====================================================================
\section{Results}
\label{sec:results}

The results are organized around the three research questions of Section~\ref{sec:rqs}. Each subsection isolates one set of variables, presents a headline visualization, lists numbered findings, and closes with a short cyber-physical interpretation. To keep the main text compact, per-cell tables that elaborate on each headline pattern are deferred to Appendices~\ref{app:adv_training_tables} and~\ref{app:weather_tables}, with explicit forward references at each point of use.

% ---------------------------------------------------------------------
\subsection{Vulnerability Profiles across Detection and Regression}
\label{sec:rq1}

\cheng{This subsection examines how adversarial degradation manifests across discrete-detection and continuous-regression outputs and where it concentrates in the input or output domain. For each model and dataset setting, we vary the attack family across the suite of Section~\ref{sec:attack_suite}. We additionally compare four YOLOv8 model sizes on GTSDB.}

\subsubsection{Detection: architecture and distribution shift}
\label{sec:rq1_det}

Clean detection performance is established on GTSRB and GTSDB in Table~\ref{tab:objdet_metrics} as a reference for subsequent attack experiments. Both detectors exceed 91\% on all GTSRB metrics. Recall drops by about 33--38 absolute points moving to GTSDB, which indicates that naturalistic scenes already remove a substantial robustness margin before any attack is applied.

\cheng{Table~\ref{tab:yolo_size} compares YOLOv8n, YOLOv8s, YOLOv8m, and YOLOv8l on GTSDB. Clean mAP@50 increases from 64.7\% for YOLOv8n to 74.6\% for YOLOv8l, but the four variants show the same ordering of attack severity. For every variant, Gaussian noise lowers mAP@50 by at most 1.5 points, RP2 by 14--29 points, and FGSM by 43--50 points, and APGD reduces mAP@50 to 3.1--6.4\%. The magnitudes differ across sizes. YOLOv8l retains the most accuracy under FGSM (31.7\% versus 17.2\% for YOLOv8n) but the least under APGD and RP2. Under APGD and RP2, mAP@50 does not vary monotonically with model size. YOLOv8s is slightly higher than YOLOv8n (6.4\% versus 4.7\%, and 52.3\% versus 50.4\%), whereas YOLOv8m and YOLOv8l are lower. The remaining experiments use YOLOv8n. The ordering of attack severity observed for YOLOv8n also holds for the other three sizes, but the magnitude of degradation differs across sizes, and the defense results are reported for YOLOv8n only.}

% \begin{table}[h]
% \centering
% \caption{Clean-data detection performance on the two sign datasets. GTSRB is sign-centric, while GTSDB contains full naturalistic driving frames.}
% \vspace{-1em}
% \label{tab:objdet_metrics}
% \small
% % \setlength{\tabcolsep}{5pt}
% \begin{tabular}{@{}lcccccc@{}}
% \toprule
% \multirow{2}{*}{\textbf{Model}} & \multicolumn{3}{c}{\textbf{GTSRB}} & \multicolumn{3}{c}{\textbf{GTSDB}} \\
% \cmidrule(lr){2-4}\cmidrule(l){5-7}
% & Precision & Recall & mAP@50 & Precision & Recall & mAP@50 \\
% \midrule
% Faster R-CNN & 91.46\% & 95.51\% & 91.36\% & 74.79\% & 62.52\% & 66.87\% \\
% YOLOv8       & 94.15\% & 96.20\% & 96.47\% & 71.75\% & 57.96\% & 64.72\% \\
% \bottomrule
% \end{tabular}
% \end{table}

\begin{table}[h]
\centering
\footnotesize

\begin{minipage}[t]{0.55\textwidth}
\centering
\caption{Clean-data detection performance (\%) on the two sign datasets.
%GTSRB is sign-centric, while GTSDB contains full naturalistic driving frames.
}
\label{tab:objdet_metrics}
\begin{tabular}{@{}lcccccc@{}}
\toprule
\multirow{2}{*}{\textbf{Model}} & \multicolumn{3}{c}{\textbf{GTSRB}} & \multicolumn{3}{c}{\textbf{GTSDB}} \\
\cmidrule(lr){2-4}\cmidrule(l){5-7}
& P. & R. & mAP@50 & P. & R. & mAP@50 \\
\midrule
Faster R-CNN & 91.46 & 95.51 & 91.36 & 74.79 & 62.52 & 66.87 \\
YOLOv8n      & 94.15 & 96.20 & 96.47 & 71.75 & 57.96 & 64.72 \\
\bottomrule
\end{tabular}
\end{minipage}%
\hfill
\cheng{
\begin{minipage}[t]{0.42\textwidth}
\centering
\caption{\cheng{YOLOv8 model-size comparison on GTSDB (mAP@50, \%).}}
\vspace{-1.5em}
\label{tab:yolo_size}
\begin{tabular}{@{}lccccc@{}}
\toprule
\textbf{Model} & Clean & Gauss. & FGSM & APGD & RP2 \\
\midrule
YOLOv8n & 64.72 & 64.47 & 17.24 & 4.69 & 50.35 \\
YOLOv8s & 70.97 & 70.65 & 23.05 & 6.41 & 52.28 \\
YOLOv8m & 72.26 & 70.89 & 22.07 & 3.83 & 49.22 \\
YOLOv8l & 74.60 & 73.11 & 31.65 & 3.07 & 45.29 \\
\bottomrule
\end{tabular}
\end{minipage}
}
\end{table}

% \begin{table}[h]
% \centering
% \caption{Clean-data detection performance on the two sign datasets.}
% \label{tab:objdet_metrics}
% \small
% \begin{tabular}{@{}lcccccc@{}}
% \toprule
% \multirow{2}{*}{\textbf{Model}} & \multicolumn{3}{c}{\textbf{GTSRB}} & \multicolumn{3}{c}{\textbf{GTSDB}} \\
% \cmidrule(lr){2-4}\cmidrule(l){5-7}
% & Precision & Recall & mAP@50 & Precision & Recall & mAP@50 \\
% \midrule
% Faster R-CNN & 91.46\% & 95.51\% & 91.36\% & 74.79\% & 62.52\% & 66.87\% \\
% YOLOv8       & 94.15\% & 96.20\% & 96.47\% & 71.75\% & 57.96\% & 64.72\% \\
% \bottomrule
% \end{tabular}
% \end{table}

\begin{figure}[t]
\centering

% Left: table
\begin{minipage}[t]{0.30\columnwidth}
  \centering
  \vspace{8pt}
  \scriptsize
  \resizebox{\linewidth}{!}{%
    \begin{tabular}{@{}lrrrr@{}}
  \toprule
  \multirow{2}{*}{\textbf{Range (m)}}
  & \multicolumn{4}{c}{\textbf{Distance errors by attack (m)}} \\
  \cmidrule(l){2-5}
  & Gaussian & FGSM & APGD & CAP \\
  \midrule
  $[0,20]$  & 0.30 & 18.34 & \textbf{34.45} & 29.62 \\
  $[20,40]$ & 0.01 & 4.25  & \textbf{8.43}  & 6.73 \\
  $[40,60]$ & 0.03 & 3.92  & \textbf{8.11}  & 6.42 \\
  $[60,80]$ & 0.14 & 4.65  & \textbf{8.49}  & 6.83 \\
  \midrule
  \cheng{\textbf{Overall}} & \cheng{0.05} & \cheng{4.71} & \cheng{\textbf{9.31}} & \cheng{7.50} \\
  \bottomrule
  \end{tabular}%
  }
\end{minipage}
\hfill
% Middle: first figure
\begin{minipage}[t]{0.36\columnwidth}
  \centering
  \vspace{0pt}
  \includegraphics[width=\linewidth]{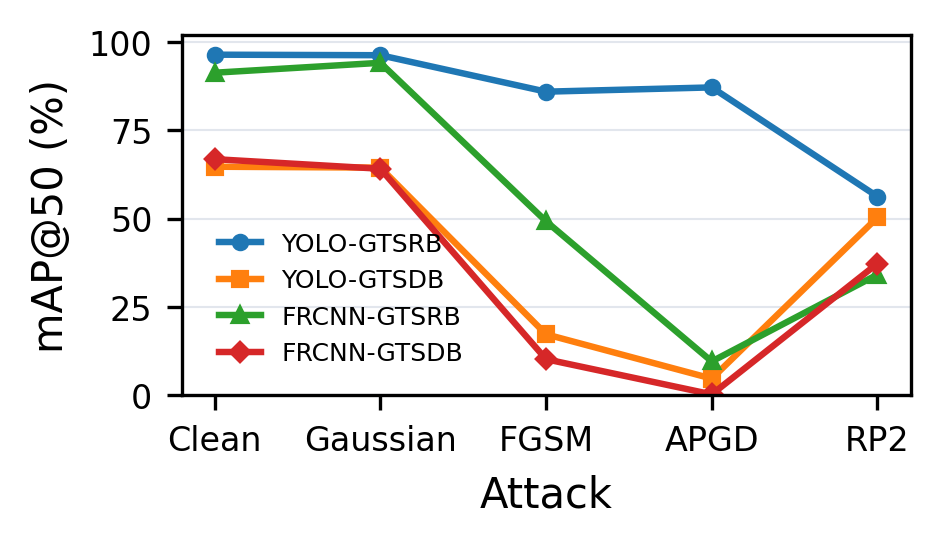}
\end{minipage}
\hfill
% Right: second figure
\begin{minipage}[t]{0.32\columnwidth}
  \centering
  \vspace{0pt}
  \includegraphics[width=\linewidth]{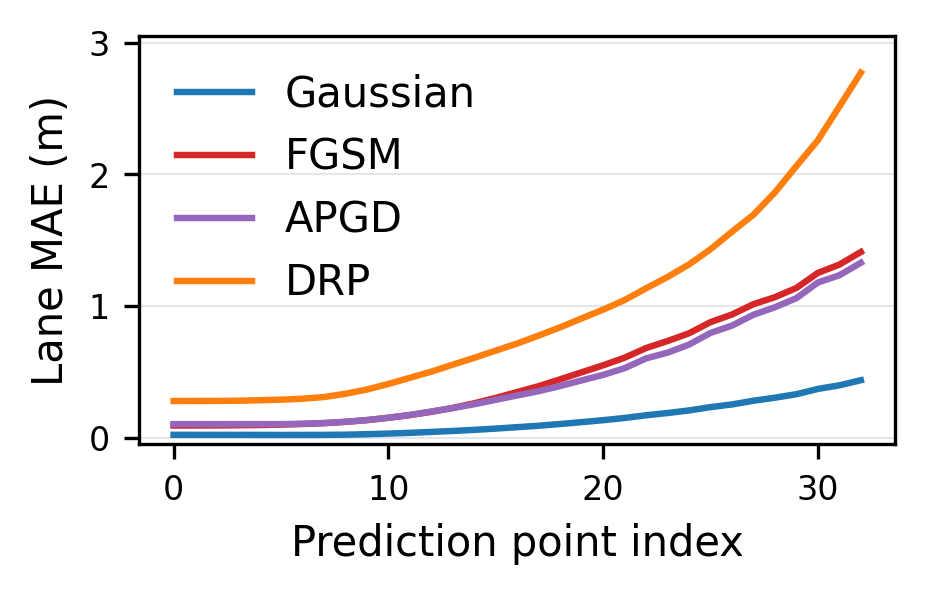}
\end{minipage}
\vspace{-1.5em}
\caption{Evaluation results under adversarial attacks. Left: range-binned relative-distance (RD) MAE. Middle: traffic-sign detection mAP@50. Right: horizon-indexed lane-line MAE.}

\Description{A combined figure summarizing attack effects on distance regression, traffic-sign detection, and lane-line prediction. The table shows that APGD and CAP produce the largest short-range distance errors, while the plots illustrate detection degradation and lane-line deviation under attack.}
\label{fig:attack_eval_combined}

\end{figure}

Fig.~\ref{fig:attack_eval_combined} visualizes the mAP@50 collapse under each attack as a function of attack family, separately for the two detectors and two datasets. The same attack acts very differently across the four (model, dataset) cells. The GTSDB cells exhibit a near-floor collapse under APGD that is not visible in GTSRB.

% \begin{figure}[h]
% \centering
% \begin{tikzpicture}
% \begin{axis}[
%   width=8.6cm, height=4.8cm,
%   ylabel={mAP@50 (\%)},
%   symbolic x coords={Clean,Gaussian,FGSM,APGD,RP2},
%   xtick=data, ymin=0, ymax=100,
%   legend style={at={(0.5,-0.28)}, anchor=north, legend columns=2, font=\scriptsize},
%   enlarge x limits=0.12, ybar=2pt, bar width=4pt,
%   grid=major, grid style={dashed,gray!30},
%   tick label style={font=\scriptsize}, label style={font=\scriptsize}
% ]
% \addplot+[fill=cDigA, draw=cDigA] coordinates {(Clean,91.36) (Gaussian,89.35) (FGSM,49.25) (APGD,9.55) (RP2,34.17)};
% \addplot+[fill=cDigB, draw=cDigB] coordinates {(Clean,66.87) (Gaussian,64.15) (FGSM,10.18) (APGD,0.23) (RP2,37.30)};
% \addplot+[fill=cAlt,  draw=cAlt]  coordinates {(Clean,96.47) (Gaussian,95.32) (FGSM,85.99) (APGD,87.20) (RP2,56.28)};
% \addplot+[fill=cPhys, draw=cPhys] coordinates {(Clean,64.72) (Gaussian,63.47) (FGSM,17.24) (APGD,4.69) (RP2,50.35)};
% \legend{FRCNN-GTSRB, FRCNN-GTSDB, YOLO-GTSRB, YOLO-GTSDB}
% \end{axis}
% \end{tikzpicture}
% \caption{Detection mAP@50 across attack families, separated by model and dataset. The GTSDB cells collapse under APGD for both detectors. YOLOv8 is consistently more robust on GTSRB but is not robust enough to survive naturalistic scenes under strong attack.}
% \label{fig:rq1_detection_collapse}
% \Description{Grouped bar plot of mAP at 50 versus attack family for four model-dataset combinations.}
% \end{figure}

\textbf{Findings.} (F1.1) The sign-centric and full-frame evaluation regimes show different degradation patterns, and the effect is architecture-dependent. APGD reduces Faster R-CNN GTSDB mAP@50 from 66.9\% to 0.2\% (a 99.7\% relative drop) and YOLOv8n from 64.7\% to 4.7\% (92.7\%). In the GTSRB sign-centric diagnostic setting, the same attack leaves YOLOv8n at 87.2\% but reduces Faster R-CNN to 9.6\%, indicating that curated sign-centric robustness should not be generalized across detector architectures or full-frame scenes. (F1.2) YOLOv8n is consistently more stable than Faster R-CNN under digital attacks, but neither detector survives APGD on naturalistic GTSDB. (F1.3) Physical traffic-sign attacks (RP2) sit between Gaussian noise and digital attacks in most mAP cells, and unlike digital attacks they are physically realizable and persistent.

\cheng{At the perception interface, the GTSDB result under APGD is a near-complete loss of detection accuracy, with mAP@50 of 0.2\% for Faster R-CNN and 4.7\% for YOLOv8n. How this loss affects planning depends on how a given planner uses sign detections and is not evaluated here.}

\subsubsection{Distance regression: range-structured failure}
\label{sec:rq1_dist}

Supercombo is next evaluated on lead-vehicle distance prediction. \cheng{The distance error profile is analyzed by range bin to describe how MAE varies with reference distance.}

% \begin{figure}[h]
% \centering
% \begin{tikzpicture}
% \begin{axis}[
%   width=8.6cm, height=4.6cm,
%   ylabel={Distance MAE (m)},
%   xlabel={Range bin (m)},
%   symbolic x coords={[0--20], [20--40], [40--60], [60--80]},
%   xtick=data, ymin=0, ymax=40,
%   legend style={at={(0.5,-0.32)}, anchor=north, legend columns=4, font=\scriptsize},
%   ybar=1pt, bar width=7pt,
%   enlarge x limits=0.18,
%   grid=major, grid style={dashed,gray!30},
%   tick label style={font=\scriptsize}, label style={font=\scriptsize}
% ]
% \addplot+[fill=cStoch, draw=cStoch] coordinates {([0--20],0.30)  ([20--40],0.01) ([40--60],0.03) ([60--80],0.14)};
% \addplot+[fill=cDigA,  draw=cDigA]  coordinates {([0--20],18.34) ([20--40],4.25) ([40--60],3.92) ([60--80],4.65)};
% \addplot+[fill=cDigB,  draw=cDigB]  coordinates {([0--20],34.45) ([20--40],8.43) ([40--60],8.11) ([60--80],8.49)};
% \addplot+[fill=cPhys,  draw=cPhys]  coordinates {([0--20],29.62) ([20--40],6.73) ([40--60],6.42) ([60--80],6.83)};
% \legend{Gaussian, FGSM, APGD, CAP}
% \end{axis}
% \end{tikzpicture}
% \caption{Lead-vehicle distance MAE by range bin under each attack on Comma2k19. The largest errors concentrate at the shortest range, where headway and braking decisions are most sensitive.}
% \label{fig:rq1_distance_bars}
% \Description{Grouped bar plot showing distance MAE at four range bins for four attacks.}
% \end{figure}

\textbf{Findings.}
\cheng{(F1.4) Under the evaluated attacks on Comma2k19, distance MAE is largest in the $[0,20]$~m bin.}
\cheng{For APGD, the reported MAE is 34.5~m in $[0,20]$~m and 8.5~m in $[60,80]$~m.}
\cheng{Under APGD, the overall MAE across all ranges is 9.3~m, less than one third of the 34.5~m observed in the $[0,20]$~m bin; FGSM (4.7~m versus 18.3~m) and CAP (7.5~m versus 29.6~m) show the same pattern.}
\cheng{For these three attacks, the MAE in the $[0,20]$~m bin is 3.7 to 3.9 times the overall MAE.}
\cheng{(F1.5) The results for each range bin describe the variation of error magnitude with reference distance, identifying the shortest evaluated range as a condition for further analysis tailored to a particular controller.}

\subsubsection{Lane-line regression: horizon-compounded failure}
\label{sec:rq1_lane}

Lane-line prediction is evaluated using lateral MAE across prediction-point indices, exposing whether attacks primarily affect near-field or far-horizon geometry.

% \begin{figure}[h]
% \centering
% \begin{tikzpicture}
% \begin{axis}[
%   width=8.6cm, height=4.6cm,
%   xlabel={Prediction point index (near to far)},
%   ylabel={Lateral MAE (m)},
%   legend style={at={(0.02,0.98)}, anchor=north west, font=\scriptsize},
%   xmin=0, xmax=32, ymin=0, ymax=3,
%   grid=major, grid style={dashed,gray!30},
%   tick label style={font=\scriptsize}, label style={font=\scriptsize}
% ]
% \addplot[domain=0:32, samples=33, thick, cStoch, dashed] {0.05 + 0.003*x};
% \addplot[domain=0:32, samples=33, thick, cDigA]   {0.10 + 0.020*x + 0.0008*x*x};
% \addplot[domain=0:32, samples=33, thick, cDigB]   {0.12 + 0.025*x + 0.0010*x*x};
% \addplot[domain=0:32, samples=33, thick, cPhys]   {0.15 + 0.040*x + 0.0020*x*x};
% \legend{Gaussian, FGSM, APGD, DRP}
% \end{axis}
% \end{tikzpicture}
% \caption{Lane-line lateral error versus prediction-point index under each attack on Comma2k19. Curves are fitted from per-point MAE values, with the raw plot in the supplementary material. Error grows with horizon for all attacks. DRP produces the largest far-horizon degradation.}
% \label{fig:rq1_lane_curves}
% \Description{Line plot of lateral MAE versus prediction point for four attacks; all curves grow toward the far horizon, DRP highest.}
% \end{figure}

\textbf{Findings.} (F1.6) Lane-line robustness is horizon-dependent.
\cheng{In the evaluated Comma2k19 settings, lateral error grows with prediction point index for each tested attack.}
\cheng{Reporting error at each prediction point describes how the degradation varies from near to far.}
\cheng{(F1.7) The evaluated DRP setting produces the largest reported lane error at the far horizon among the tested attacks.}

\subsubsection{Synthesis}
\label{sec:rq1_synth}
\cheng{These results answer RQ1 by describing how adversarial degradation varies across the evaluated output structures and conditions.}
Detection can fail discontinuously on naturalistic scenes, distance regression degrades most severely at short range in our evaluated cells, and lane prediction degrades most strongly at long horizon.
\cheng{The profiles by range and prediction point retain the conditioning information associated with these regression patterns.}
\cheng{The output taxonomy in Section~\ref{sec:tasks} organizes the diagnostics used to report these patterns for each task.}

% ---------------------------------------------------------------------
\subsection{Environment and Attack Interaction}
\label{sec:rq2}

This subsection isolates how naturalistic distribution shift and adverse weather modulate adversarial degradation. Model and attack suite are held fixed and the environment is varied. The deviation from a linear-additive null is then quantified using the residual $R$ defined in Eq.~\eqref{eq:nonadditivity}.

\subsubsection{Sign-centric versus full-frame detection}
\label{sec:rq2_distshift}
The clean detection results in Table~\ref{tab:objdet_metrics} show that the sign-centric GTSRB diagnostic setting and the full-frame GTSDB setting have different operating points, since scene clutter, scale variation, visibility changes, and localization difficulty reduce recall before any adversarial perturbation. Because the two datasets differ in both image framing and annotation structure, this comparison should not be interpreted as an isolated causal estimate of domain shift. It nevertheless shows that attack conclusions can change when moving from cropped signs to naturalistic scenes. Under APGD, Faster R-CNN falls from 9.6\% mAP@50 on GTSRB to 0.2\% on GTSDB, and YOLOv8n falls from 87.2\% to 4.7\%. Thus full-frame scene complexity changes not only the clean operating point but also the observed attack response, with the largest degradation under digital white-box attacks.

\subsubsection{Weather and attack on regression}
\label{sec:rq2_weather}

\begin{figure}[t]
\centering

% ---------- Left: heatmap ----------
\begin{minipage}[t]{0.31\linewidth}
\vspace{0pt}
\centering
\begin{tikzpicture}
\begin{axis}[
  width=0.88\linewidth, height=3.8cm,
  colorbar,
  colorbar style={width=4pt, font=\tiny},
  colormap={figthreewarm}{color(0)=(white) color(0.45)=(cHeatLow) color(0.75)=(cHeatMid) color(1)=(cDigB)},
  point meta min=0, point meta max=30,
  xlabel={Attack}, ylabel={Weather},
  xtick={0,1,2,3,4},
  xticklabels={Clean,Gaussian,FGSM,APGD,CAP},
  x tick label style={rotate=35, anchor=east, font=\tiny},
  ytick={0,1,2,3,4},
  yticklabels={Normal,Backlight,Rain,Night,Fog},
  enlargelimits=false,
  tick label style={font=\tiny},
  label style={font=\tiny}
]
\addplot[matrix plot*, mesh/cols=5, point meta=explicit] table[meta=C] {
x y C
0 0 0
1 0 0.36
2 0 3.64
3 0 6.93
4 0 7.55
0 1 10.37
1 1 10.47
2 1 11.08
3 1 12.52
4 1 12.92
0 2 12.73
1 2 13.28
2 2 16.48
3 2 19.35
4 2 19.39
0 3 9.93
1 3 10.27
2 3 13.15
3 3 18.30
4 3 18.63
0 4 10.46
1 4 11.36
2 4 18.51
3 4 27.80
4 4 29.49
};
\end{axis}
\end{tikzpicture}
\end{minipage}
\hfill
% ---------- Middle: table ----------
\begin{minipage}[t][][c]{0.31\linewidth}
\vspace{5pt}
\centering
% \scriptsize
\setlength{\tabcolsep}{2pt}
\begin{tabular}{@{}lccc@{}}
\toprule
\textbf{Weather} & \textbf{FGSM} & \textbf{APGD} & \textbf{CAP} \\
\midrule
Night     & $-0.42$ & $+1.44$ & $+1.15$ \\
Backlight & $-2.93$ & $-4.78$ & $-5.00$ \\
Fog       & $+4.41$ & $\bm{+10.41}$ & $\bm{+11.48}$ \\
Rain      & $+0.11$ & $-0.31$ & $-0.89$ \\
\bottomrule
\end{tabular}
\end{minipage}
\hfill
% ---------- Right: scatter ----------
\begin{minipage}[t]{0.31\linewidth}
\vspace{0pt}
\centering
\begin{tikzpicture}
\begin{axis}[
  width=\linewidth, height=3.8cm,
  xlabel={Predicted additive error (m)},
  ylabel={Observed error (m)},
  xmin=0, xmax=22, ymin=0, ymax=32,
  legend style={
    at={(0.01,0.99)},
    anchor=north west,
    font=\tiny,
    fill=white,
    inner sep=1.5pt
  },
  grid=major,
  grid style={dashed, gray!30},
  tick label style={font=\tiny},
  xlabel style={font=\tiny},
  ylabel style={font=\tiny, yshift=-5pt}
]
\addplot[domain=0:22, samples=2, thick, black, dashed] {x};
\addplot[only marks, mark=*, mark options={fill=cDigA, draw=cDigA, scale=0.9}] coordinates {
  (13.57,13.15) (16.86,18.30) (17.48,18.63)
};
\addplot[only marks, mark=square*, mark options={fill=cAlt, draw=cAlt, scale=0.9}] coordinates {
  (14.01,11.08) (17.30,12.52) (17.92,12.92)
};
\addplot[only marks, mark=triangle*, mark options={fill=cDigB, draw=cDigB, scale=1.1}] coordinates {
  (14.10,18.51) (17.39,27.80) (18.01,29.49)
};
\addplot[only marks, mark=diamond*, mark options={fill=cPhys, draw=cPhys, scale=1.0}] coordinates {
  (16.37,16.48) (19.66,19.35) (20.28,19.39)
};
\legend{$y=x$, Night, Backlight, Fog, Rain}
\end{axis}
\end{tikzpicture}
\end{minipage}

\vspace{-1em}
\caption{Weather--attack interaction analysis for distance regression. The left heatmap reports distance error across CARLA weather and attack conditions. The middle table reports the non-additivity residual $R(w,a)$ in meters, where positive values indicate degradation beyond the additive baseline. The right scatter plot compares observed errors with the linear-additive null model. Fog under APGD and CAP exhibits the strongest non-additive effect.}
\label{fig:rq2_weather_attack_summary}
\Description{Composite figure with a heatmap of distance error on the left, a non-additivity residual table in the middle, and a scatter plot comparing observed and additive predicted errors on the right. Fog under APGD and CAP shows the strongest synergistic degradation.}
\end{figure}
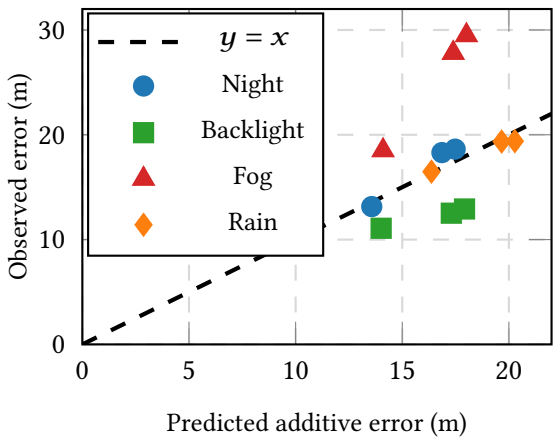

Table~\ref{tab:weather_attack_combined} reports both regression tasks across the weather-attack grid. Fig.~\ref{fig:rq2_weather_attack_summary} renders the distance half as a heatmap and reports the corresponding non-additivity analysis. The fog by strong-attack corner is darker than either marginal, which signals synergistic damage that is quantified next.

\begin{table}[h]
\centering
\caption{Distance error (m) and lane lateral MAE (m) under different CARLA weather conditions and attacks.}
\vspace{-1em}
\label{tab:weather_attack_combined}
\resizebox{0.9\columnwidth}{!}
{%
\begin{tabular}{lccccc|ccccc}
\toprule
\multirow{2}{*}{\textbf{Weather}}
& \multicolumn{5}{c|}{\textbf{Distance error (m)}}
& \multicolumn{5}{c}{\textbf{Lane lateral MAE (m)}} \\
\cmidrule(lr){2-6} \cmidrule(l){7-11}
& Clean & Gaussian & FGSM & APGD & CAP
& Clean & Gaussian & FGSM & APGD & DRP \\
\midrule
Normal    & --    & 0.36  & 3.64  & 6.93  & 7.55  & --   & 0.15 & 0.57 & 0.78 & 0.74 \\
Night     & 9.93  & 10.27 & 13.15 & 18.30 & 18.63 & 0.61 & 0.65 & 0.89 & 1.35 & 1.16 \\
Backlight & 10.37 & 10.47 & 11.08 & 12.52 & 12.92 & 0.43 & 0.45 & 0.45 & 0.75 & 0.77 \\
Fog       & 10.46 & 11.36 & 18.51 & 27.80 & 29.49 & 1.10 & 1.20 & 1.53 & 1.91 & 2.25 \\
Rain      & 12.73 & 13.28 & 16.48 & 19.35 & 19.39 & 0.49 & 0.55 & 0.72 & 0.94 & 1.50 \\
\bottomrule
\end{tabular}%
}
\end{table}

% \begin{figure}[h]
% \centering
% \begin{tikzpicture}
% \begin{axis}[
%   width=8.4cm, height=4.4cm,
%   colorbar,
%   colorbar style={width=6pt, font=\scriptsize},
%   colormap={figthreewarm}{color(0)=(white) color(0.45)=(cHeatLow) color(0.75)=(cHeatMid) color(1)=(cDigB)},
%   point meta min=0, point meta max=30,
%   xlabel={Attack}, ylabel={Weather},
%   xtick={0,1,2,3,4}, xticklabels={Clean,Gaussian,FGSM,APGD,CAP},
%   ytick={0,1,2,3,4}, yticklabels={Normal,Backlight,Rain,Night,Fog},
%   enlargelimits=false,
%   tick label style={font=\scriptsize}, label style={font=\scriptsize}
% ]
% \addplot[matrix plot*, mesh/cols=5, point meta=explicit] table[meta=C] {
% x y C
% 0 0 0
% 1 0 0.36
% 2 0 3.64
% 3 0 6.93
% 4 0 7.55
% 0 1 10.37
% 1 1 10.47
% 2 1 11.08
% 3 1 12.52
% 4 1 12.92
% 0 2 12.73
% 1 2 13.28
% 2 2 16.48
% 3 2 19.35
% 4 2 19.39
% 0 3 9.93
% 1 3 10.27
% 2 3 13.15
% 3 3 18.30
% 4 3 18.63
% 0 4 10.46
% 1 4 11.36
% 2 4 18.51
% 3 4 27.80
% 4 4 29.49
% };
% \end{axis}
% \end{tikzpicture}
% \caption{Distance error heatmap across CARLA weather and attack. The fog by APGD and fog by CAP corner exceeds the additive baseline by more than 10~m, as quantified in Fig.~\ref{fig:rq2_nonadditive}.}
% \label{fig:rq2_heatmap_distance}
% \Description{Heatmap of distance MAE with weather on the y-axis and attack on the x-axis; fog and night rows are darker, APGD and CAP columns are darker, and the intersection cells are darkest.}
% \end{figure}

\subsubsection{Quantifying non-additivity}
\label{sec:rq2_nonadd}

The non-additivity residual $R(w, a)$ from Eq.~\eqref{eq:nonadditivity} is computed for distance regression. The middle panel of Fig.~\ref{fig:rq2_weather_attack_summary} reports the four \{Night, Backlight, Fog, Rain\} by \{FGSM, APGD, CAP\} residual cells. A positive $R$ indicates degradation beyond the linear-additive baseline. The right panel shows the same data as a scatter against the additive prediction; points above the diagonal indicate positive non-additivity.

\textbf{Findings.} (F2.1) Full-frame naturalistic evaluation exposes stronger digital-attack degradation than the sign-centric diagnostic setting. APGD is severe on both sign datasets, but the full-frame GTSDB setting pushes both detectors near the floor, suggesting that scene complexity and adversarial perturbation should be evaluated jointly rather than inferred from cropped signs alone. (F2.2) Weather and attack show non-additive patterns. Fog combined with APGD distance error is 27.80~m versus a linear-additive prediction of 17.39~m, a descriptive residual of $+10.41$~m. Fog combined with CAP shows a similar $+11.48$~m residual.
\cheng{(F2.3) Backlight exhibits subadditive contrasts in distance error.}
\cheng{The reported backlight residuals range from $-3$ to $-5$~m under Eq.~\eqref{eq:nonadditivity}.}
(F2.4) Lane-line lateral error compounds under fog combined with DRP. Fog combined with DRP reaches 2.25~m lateral MAE, approximately three times the normal-weather DRP value of 0.74~m.

For control-oriented interpretation, this means that clean-weather attack benchmarks can underestimate fog-condition behavior by an order of meters of distance error and a multiplicative factor on lane error. Joint evaluation across the weather-attack grid is therefore necessary before drawing deployment-facing conclusions.

\subsubsection{Synthesis}
\label{sec:rq2_synth}
These results answer RQ2 by showing that environment is not a passive backdrop. Full-frame naturalistic scenes expose stronger digital-attack degradation than sign-centric diagnostics, while CARLA weather changes regression errors in attack-specific ways.
\cheng{Fog combined with APGD or CAP shows positive interaction residuals, while backlight shows negative residuals and night raises the clean baseline.}
\cheng{Reporting the evaluated regression errors for each combination of weather and attack preserves these differences across conditions.}

% ---------------------------------------------------------------------
\subsection{Defense Alignment and Transfer}
\label{sec:rq3}

This subsection isolates which defense mechanisms transfer across attack families and environments. We use the defender lens of Section~\ref{sec:defender}. \cheng{We examine transfer across attack families and environments as specified by the defender model.} We therefore read transfer in two ways, first across attack families within a fixed environment and then across weather conditions for the same perception task.

\subsubsection{Adversarial training: matched-attack versus cross-attack}
\label{sec:rq3_at}

Adversarial training is evaluated by training (or fine-tuning) with examples generated from one attack family and testing across attack families. The diagonal pattern in Table~\ref{tab:adv_training_map50} is the dominant signal. Matched training increases the diagonal cells by 5 to 75 absolute points relative to the worst off-diagonal in the same row on GTSRB. On GTSDB the matched-attack effect persists but the absolute level is much lower. Even APGD-trained Faster R-CNN reaches only 1.49\% mAP@50 under APGD, which indicates that the full-frame setting is not solved by matched training alone. The corresponding range-binned and weather-conditioned regression results, which extend the same matched-versus-cross pattern to distance and lane prediction, are reported in Appendix~\ref{app:adv_training_tables} (Tables~\ref{tab:app_adv_training_distance} and~\ref{tab:app_adv_training_lane_carla}).

\begin{table}[h]
\centering
\caption{Adversarial training on GTSRB and GTSDB (mAP@50, \%). Rows are evaluation attacks. Columns are training attacks. Diagonal cells, where train equals eval, are highlighted.}
\vspace{-1em}
\label{tab:adv_training_map50}
\small
\setlength{\tabcolsep}{4pt}
% \resizebox{\columnwidth}{!}
{%
\begin{tabular}{@{}llcccccccc@{}}
\toprule
\multirow{2}{*}{Dataset} & \multirow{2}{*}{Eval}
& \multicolumn{4}{c}{Faster R-CNN train attack}
& \multicolumn{4}{c}{YOLOv8n train attack} \\
\cmidrule(lr){3-6}\cmidrule(l){7-10}
& & Gaussian & FGSM & APGD & RP2 & Gaussian & FGSM & APGD & RP2 \\
\midrule
\multirow{4}{*}{GTSRB}
& Gaussian & \cellcolor{cTableHi}94.99 & 92.03 & 94.55 & 93.38 & \cellcolor{cTableHi}96.64 & 95.80 & 96.45 & 91.12 \\
& FGSM     & 55.60 & \cellcolor{cTableHi}88.49 & 85.55 & 60.69 & 90.82 & \cellcolor{cTableHi}95.70 & 96.20 & 84.89 \\
& APGD & 17.84 & 84.67 & \cellcolor{cTableHi}92.08 & 31.53 & 91.32 & 95.60 & \cellcolor{cTableHi}96.28 & 84.43 \\
& RP2      & 34.07 & 29.62 & 33.52 & \cellcolor{cTableHi}86.47 & 48.76 & 51.73 & 51.90 & \cellcolor{cTableHi}93.93 \\
\midrule
\multirow{4}{*}{GTSDB}
& Gaussian & \cellcolor{cTableHi}65.41 & 67.01 & 64.80 & 54.52 & \cellcolor{cTableHi}66.63 & 63.29 & 62.47 & 64.16 \\
& FGSM     & 9.95  & \cellcolor{cTableHi}16.29 & 18.33 & 7.83 & 19.07 & \cellcolor{cTableHi}26.98 & 23.45 & 17.79 \\
& APGD & 0.17  & 0.59  & \cellcolor{cTableHi}1.49 & 0.15 & 4.83 & 24.43 & \cellcolor{cTableHi}24.26 & 4.65 \\
& RP2      & 40.41 & 41.12 & 36.84 & \cellcolor{cTableHi}50.19 & 52.11 & 45.64 & 45.12 & \cellcolor{cTableHi}54.96 \\
\bottomrule
\end{tabular}
}
\end{table}

% \begin{figure}[h]
% \centering
% \begin{tikzpicture}
% \begin{axis}[
%   width=8.6cm, height=4.2cm,
%   ylabel={mAP@50 (\%)},
%   symbolic x coords={Gaussian,FGSM,APGD,RP2},
%   xtick=data,
%   ymin=0, ymax=100,
%   legend style={at={(0.5,-0.32)}, anchor=north, legend columns=2, font=\scriptsize},
%   ybar=2pt, bar width=8pt,
%   enlarge x limits=0.18,
%   grid=major, grid style={dashed,gray!30},
%   tick label style={font=\scriptsize}, label style={font=\scriptsize}
% ]
% \addplot+[fill=cAlt,  draw=cAlt]  coordinates {(Gaussian,94.99) (FGSM,88.49) (APGD,92.08) (RP2,86.47)};
% \addplot+[fill=cDigA, draw=cDigA] coordinates {(Gaussian,93.32) (FGSM,67.28) (APGD,44.68) (RP2,32.37)};
% \legend{Matched (diagonal), Cross-attack mean (off-diagonal)}
% \end{axis}
% \end{tikzpicture}
% \caption{Faster R-CNN on GTSRB. Matched-attack mAP@50 versus cross-attack mean for the same evaluation attack. The matched minus cross gap is 0 to 47 absolute points and is largest for APGD and RP2.}
% \label{fig:rq3_diagonal_gain}
% \Description{Bar plot comparing matched-attack and cross-attack mAP for Faster R-CNN on GTSRB.}
% \end{figure}

\textbf{Findings.} (F3.1) Matched training provides the largest observed robustness gain under the evaluated protocol. APGD-trained Faster R-CNN raises GTSRB APGD mAP@50 from 17.84\% (Gaussian-trained) to 92.08\%, and RP2-trained YOLOv8n raises GTSRB RP2 mAP@50 from 48.76\% to 93.93\%. (F3.2) Cross-family transfer is asymmetric. Digital training transfers among digital attacks but not to RP2, and RP2 training transfers to RP2 but degrades digital-attack performance. (F3.3) The full-frame GTSDB setting remains challenging even after matched training. APGD-trained Faster R-CNN GTSDB APGD mAP@50 is 1.49\%, so matched training is useful but not sufficient in that evaluation regime.

\subsubsection{Test-time preprocessing: signal-level coverage and its limits}
\label{sec:rq3_pp}

\begin{figure}
    \centering
    \includegraphics[width=0.65\linewidth]{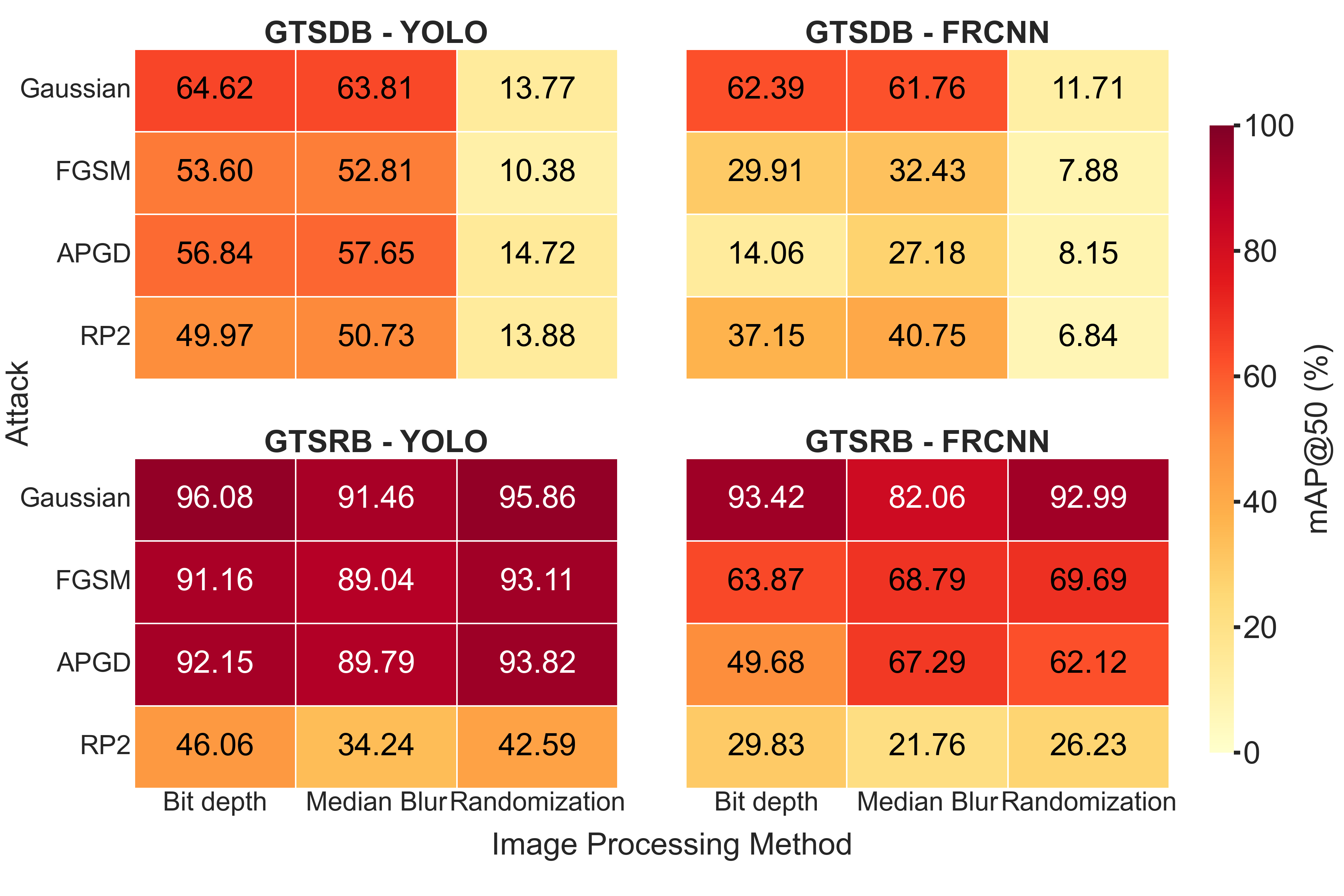}
        \vspace{-1em}

    \caption{Road-sign detection mAP@50 (\%) after preprocessing.}
    \label{fig:road_sign_image_processing}
    \Description{Bar chart or grouped plot of road-sign detection mAP at 50 percent IoU after bit-depth reduction, median blur, and randomization under Gaussian, FGSM, APGD, and RP2 attacks.}
\end{figure}

Preprocessing is evaluated as a non-adaptive defense without retraining. Detection results in Fig.~\ref{fig:road_sign_image_processing} show that preprocessing partially improves GTSRB mAP under the evaluated attacks but is unstable on GTSDB. Randomization in particular suffers an extreme accuracy--robustness trade-off, falling below 15\% mAP@50 across attacks on GTSDB. The range-binned signed-distance results in Table~\ref{tab:image_processing_results_combined} expose a more subtle pattern. Randomization changes the near-range signed error under strong attack but introduces approximately 21--24~m underestimation at long range. Because Table~\ref{tab:image_processing_results_combined} reports signed error rather than MAE, these values should be read as bias diagnostics rather than direct error-recovery measurements. Median blur and bit-depth do not introduce the same long-range bias but amplify near-range signed error under digital attacks. The corresponding behavior across CARLA weather is intentionally deferred to Appendix~\ref{app:weather_tables} (Tables~\ref{tab:app_imgproc_distance_weather} and~\ref{tab:app_imgproc_lane_weather}) to avoid duplicating weather tables in the main text.

\begin{table}[t]
\centering
\caption{Range-binned signed distance error (m) after image preprocessing on Comma2k19. Negative entries denote distance underestimation. Weather-conditioned preprocessing results are reported only in Appendix~\ref{app:weather_tables} to avoid duplicating the appendix tables in the main text.}
\label{tab:image_processing_results_combined}
\small
\vspace{-1em}
\setlength{\tabcolsep}{3pt}
% \resizebox{\columnwidth}{!}
{%
\begin{tabular}{@{}lrrrrrrrrrrrr@{}}
\toprule
\multirow{2}{*}{\textbf{Range}} & \multicolumn{3}{c}{\textbf{Gaussian}} & \multicolumn{3}{c}{\textbf{FGSM}} & \multicolumn{3}{c}{\textbf{APGD}} & \multicolumn{3}{c}{\textbf{CAP}} \\
\cmidrule(lr){2-4}\cmidrule(lr){5-7}\cmidrule(lr){8-10}\cmidrule(l){11-13}
& MB & Rand. & BD & MB & Rand. & BD & MB & Rand. & BD & MB & Rand. & BD \\
\midrule
$[0,20]$  & \textbf{-0.02} & 4.51 & 1.66 & 17.60 & \textbf{4.62} & 19.47 & 25.57 & \textbf{5.04} & 28.87 & 25.55 & \textbf{4.73} & 28.17 \\
$[20,40]$ & -0.12 & -0.21 & -0.53 & 6.19 & 0.40 & 6.04 & 6.65 & -0.20 & 7.89 & 6.16 & 0.16 & 6.92 \\
$[40,60]$ & -0.89 & -11.44 & -2.33 & 0.66 & -10.23 & -0.25 & 1.37 & -11.56 & 0.75 & 1.58 & -11.44 & 1.00 \\
$[60,80]$ & -1.89 & \textbf{-24.18} & -2.57 & 1.02 & \textbf{-21.99} & -0.89 & 2.20 & \textbf{-21.25} & 0.94 & 1.98 & \textbf{-21.38} & 0.64 \\
\bottomrule
\end{tabular}%
}
\par\vspace{2pt}
\parbox{\columnwidth}{%
\centering\footnotesize
MB: median blur; Rand.: randomization; BD: bit-depth reduction.
}

\end{table}

\textbf{Findings.} (F3.4) Preprocessing is not universal under the non-adaptive protocol. No single preprocessing operator is best across all attack-task cells. (F3.5) Randomization trades near-range signed-error changes for long-range bias. Under APGD, its $[0,20]$~m signed error is 5.04~m, \cheng{but it introduces $-21$ to $-24$~m bias at $[60,80]$~m, which lengthens the following gap rather than shortening it (Table~\ref{tab:headway_shift}).} Since the table reports signed error, this should not be interpreted as an MAE reduction without the corresponding absolute-error table.

\subsubsection{Diffusion restoration: visual fidelity and geometric fidelity}
\label{sec:rq3_diff}

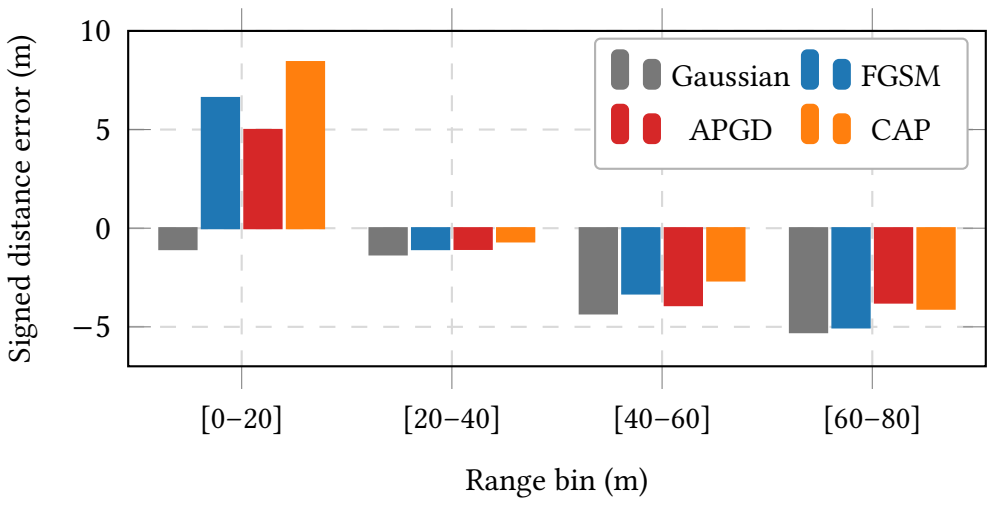
\begin{figure}[h]
\centering

\begin{minipage}[t]{0.48\textwidth}
\vspace{0pt}
\centering
%\small
\begin{tabular}{@{}lrrrr@{}}
\toprule
\textbf{Attack} 
& \multicolumn{2}{c}{\textbf{YOLOv8n}} 
& \multicolumn{2}{c}{\textbf{Faster R-CNN}} \\
\cmidrule(lr){2-3} \cmidrule(l){4-5}
& \textbf{GTSDB} & \textbf{GTSRB} 
& \textbf{GTSDB} & \textbf{GTSRB} \\
\midrule
APGD     & 21.11 & 89.55 & 12.57 & 20.49 \\
FGSM     & 25.02 & 88.26 & 12.48 & 53.82 \\
Gaussian & 37.94 & 96.36 & 17.78 & 94.30 \\
RP2      & 33.71 & 55.54 & 15.82 & 34.33 \\
\bottomrule
\end{tabular}
\end{minipage}
\hfill
\begin{minipage}[t]{0.48\textwidth}
\vspace{0pt}
\centering
\begin{tikzpicture}
\begin{axis}[
  width=\linewidth, height=3.8cm,
  ylabel={Signed distance error (m)},
  xlabel={Range bin (m)},
  symbolic x coords={[0--20], [20--40], [40--60], [60--80]},
  xtick=data,
  ymin=-7, ymax=10,
  ybar=1pt, bar width=7pt,
  enlarge x limits=0.18,
  grid=major, grid style={dashed,gray!30},
  tick label style={font=\scriptsize}, 
  label style={font=\scriptsize},
  legend style={
    at={(0.98,0.98)},
    anchor=north east,
    font=\scriptsize,
    draw=black!30,
    fill=white,
    rounded corners=1pt
  },
  legend columns=2
]
\addplot+[fill=cStoch, draw=cStoch] coordinates {([0--20],-1.06) ([20--40],-1.33) ([40--60],-4.32) ([60--80],-5.27)};
\addplot+[fill=cDigA,  draw=cDigA]  coordinates {([0--20], 6.60) ([20--40],-1.06) ([40--60],-3.31) ([60--80],-5.03)};
\addplot+[fill=cDigB,  draw=cDigB]  coordinates {([0--20], 4.98) ([20--40],-1.05) ([40--60],-3.90) ([60--80],-3.77)};
\addplot+[fill=cPhys,  draw=cPhys]  coordinates {([0--20], 8.42) ([20--40],-0.67) ([40--60],-2.65) ([60--80],-4.08)};
\legend{Gaussian, FGSM, APGD, CAP}
\end{axis}
\end{tikzpicture}
\end{minipage}
\vspace{-1em}
\caption{Left: mAP@50 (\%) after DiffPIR restoration for YOLOv8n and Faster R-CNN on GTSDB and GTSRB under four attacks. Right: signed distance error after DiffPIR restoration by range bin, showing changed near-range signed error and systematic negative bias in medium- and long-range bins.}
\label{fig:rq3_diffpir_combined}
\Description{Combined figure with a left table showing road-sign detection mAP@50 after DiffPIR restoration and a right bar plot showing signed distance error by range bin.}

\end{figure}

Diffusion-based restoration is evaluated using DiffPIR. Detection mAP@50 across all four attack families is summarized in Fig. \ref{fig:rq3_diffpir_combined} (Left). The headline regression result appears in Fig. \ref{fig:rq3_diffpir_combined} (Right). The corresponding weather-conditioned distance and lane-line results are reported in Appendix~\ref{app:weather_tables} (Tables~\ref{tab:app_diffpir_distance_weather} and~\ref{tab:app_diffpir_lane_weather}).

\textbf{Findings.} (F3.6) Diffusion restoration can trade visual recovery for systematic geometric bias. Under APGD, DiffPIR changes the short-range signed distance error to 4.98~m and introduces $-3.77$ to $-3.90$~m bias at $[40,80]$~m. Because this is signed error, it should not be compared directly against the undefended APGD MAE of 34.45~m as an MAE recovery measurement. (F3.7) Lane-line errors under fog combined with DRP worsen with DiffPIR. DiffPIR yields 8.35~m lateral error at fog combined with DRP, which exceeds the no-defense baseline of 2.25~m.

\subsubsection{Supervised adversarial contrastive: representation-level transfer}
\label{sec:rq3_scl}

Supervised adversarial contrastive training adds a contrastive objective with adversarial-positive pairs to the standard task loss. The matched-attack diagonal pattern in Table~\ref{tab:contrastive_map50} is preserved, but cross-family transfer improves over plain adversarial training in several cells, especially for YOLOv8n on GTSDB. APGD-positive contrastive YOLOv8n reaches 40.23\% APGD mAP@50 on GTSDB versus 24.26\% from plain APGD adversarial training in Table~\ref{tab:adv_training_map50}, a 16-point absolute gain at the same evaluation. The corresponding regression results across CARLA weather, which show the same pattern but do not close the digital and physical gap, are reported in Appendix~\ref{app:weather_tables} (Tables~\ref{tab:app_contrastive_distance_carla} and~\ref{tab:app_contrastive_lane_carla}).

\begin{table}[h]
\centering
\caption{Supervised adversarial contrastive training on GTSRB and GTSDB (mAP@50, \%). Diagonal cells are highlighted.}
\vspace{-1em}
\label{tab:contrastive_map50}
\small
\setlength{\tabcolsep}{4pt}
% \resizebox{\columnwidth}{!}
{%
\begin{tabular}{@{}llcccc|cccc@{}}
\toprule
\multirow{2}{*}{Dataset} & \multirow{2}{*}{Eval}
& \multicolumn{4}{c|}{Faster R-CNN} & \multicolumn{4}{c}{YOLOv8n} \\
\cmidrule(lr){3-6}\cmidrule(l){7-10}
& & Gaussian & FGSM & APGD & RP2 & Gaussian & FGSM & APGD & RP2 \\
\midrule
\multirow{4}{*}{GTSRB}
& Gaussian & \cellcolor{cTableHi}94.28 & 93.78 & 95.45 & 93.12 & \cellcolor{cTableHi}96.35 & 96.45 & 97.12 & 91.08 \\
& FGSM     & 56.34 & \cellcolor{cTableHi}90.56 & 88.23 & 61.45 & 88.12 & \cellcolor{cTableHi}96.28 & 96.78 & 85.23 \\
& APGD & 18.56 & 87.34 & \cellcolor{cTableHi}93.56 & 32.78 & 88.25 & 95.67 & \cellcolor{cTableHi}96.45 & 84.67 \\
& RP2      & 34.78 & 30.56 & 34.23 & \cellcolor{cTableHi}86.23 & 49.43 & 52.18 & 52.45 & \cellcolor{cTableHi}92.45 \\
\midrule
\multirow{4}{*}{GTSDB}
& Gaussian & \cellcolor{cTableHi}67.45 & 70.45 & 68.34 & 56.12 & \cellcolor{cTableHi}69.28 & 68.67 & 68.12 & 67.12 \\
& FGSM     & 14.23 & \cellcolor{cTableHi}26.78 & 28.56 & 12.34 & 24.35 & \cellcolor{cTableHi}42.45 & 35.67 & 22.78 \\
& APGD & 2.34  & 8.45  & \cellcolor{cTableHi}10.67 & 1.89 & 10.82 & 38.56 & \cellcolor{cTableHi}40.23 & 9.45 \\
& RP2      & 42.56 & 43.67 & 39.45 & \cellcolor{cTableHi}52.45 & 54.67 & 50.34 & 48.23 & \cellcolor{cTableHi}58.34 \\
\bottomrule
\end{tabular}
}
\end{table}

\textbf{Findings.} (F3.8) Contrastive training improves cross-attack transfer over plain adversarial training, with a $+16$ absolute-point gain on YOLOv8n GTSDB APGD versus matched plain adversarial training. (F3.9) The digital and physical gap is not closed. APGD-trained contrastive models still under-perform RP2-trained models when evaluated against RP2.

\subsubsection{\cheng{Equivalent headway shift across defenses}}
\label{sec:rq3_headway}

\cheng{Table~\ref{tab:headway_shift} converts the range-binned signed bias under APGD into the equivalent steady-state headway shift of Eq.~\eqref{eq:headway_shift} for each defense method. For distance regression, APGD ascends the predicted lead distance, so the undefended model overestimates the gap ($\mathrm{Bias}_B > 0$) and every entry in the row None is negative. The speeds of 10, 20, and 30~m/s are a parameter sweep and are not the speeds of the evaluated frames.}

\cheng{\textbf{Findings.} (F3.10) The sign of the residual bias determines the direction of the headway shift. Randomization leaves a larger absolute bias than the undefended model at $[60,80]$~m, yet it lengthens the headway by 2.12~s at 10~m/s, whereas the undefended overestimation shortens it by 0.85~s. (F3.11) Every evaluated defense still shortens the headway in the $[0,20]$~m bin, by 0.50 to 2.89~s at 10~m/s. Median blur and bit-depth reduction leave the largest shifts, 2.56 and 2.89~s, while the other defenses stay within 0.88~s. (F3.12) Adversarial training and DiffPIR keep the shift within 0.4~s in every bin at 20~m/s. The shift is negative in all bins for adversarial training and positive beyond 20~m for DiffPIR. Contrastive training reduces the shift at $[0,20]$~m but enlarges it to 2.61 and 4.32~s at $[40,80]$~m. These values are steady-state conversions under Eq.~\eqref{eq:cth} and are not collision or safety outcomes.}

\begin{table}[t]
\centering
\caption{\cheng{Equivalent steady-state headway shift under APGD on Comma2k19, by range bin and ego speed $v$ m/s. Negative entries denote a headway shorter than the steady-state headway without bias.}}
\vspace{-1em}
\label{tab:headway_shift}
\small
\setlength{\tabcolsep}{3pt}
\cheng{
\begin{tabular}{@{}lrrrrrrrrrrrr@{}}
\toprule
 & \multicolumn{3}{c}{$[0,20]$ m} & \multicolumn{3}{c}{$[20,40]$ m} & \multicolumn{3}{c}{$[40,60]$ m} & \multicolumn{3}{c}{$[60,80]$ m} \\
\cmidrule(lr){2-4}\cmidrule(lr){5-7}\cmidrule(lr){8-10}\cmidrule(l){11-13}
\textbf{Defense} ($v$) & 10 & 20 & 30 & 10 & 20 & 30 & 10 & 20 & 30 & 10 & 20 & 30 \\
\midrule
None        & $-3.45$ & $-1.72$ & $-1.15$ & $-0.84$ & $-0.42$ & $-0.28$ & $-0.81$ & $-0.41$ & $-0.27$ & $-0.85$ & $-0.42$ & $-0.28$ \\
Preprocessing (Rand.)   & $-0.50$ & $-0.25$ & $-0.17$ & $+0.02$ & $+0.01$ & $+0.01$ & $+1.16$ & $+0.58$ & $+0.39$ & $+2.12$ & $+1.06$ & $+0.71$ \\
Preprocessing (MB)      & $-2.56$ & $-1.28$ & $-0.85$ & $-0.67$ & $-0.33$ & $-0.22$ & $-0.14$ & $-0.07$ & $-0.05$ & $-0.22$ & $-0.11$ & $-0.07$ \\
Preprocessing (BD)      & $-2.89$ & $-1.44$ & $-0.96$ & $-0.79$ & $-0.39$ & $-0.26$ & $-0.08$ & $-0.04$ & $-0.03$ & $-0.09$ & $-0.05$ & $-0.03$ \\
Adversarial training    & $-0.75$ & $-0.37$ & $-0.25$ & $-0.36$ & $-0.18$ & $-0.12$ & $-0.29$ & $-0.15$ & $-0.10$ & $-0.32$ & $-0.16$ & $-0.11$ \\
Contrastive & $-0.88$ & $-0.44$ & $-0.29$ & $-0.80$ & $-0.40$ & $-0.27$ & $-2.61$ & $-1.31$ & $-0.87$ & $-4.32$ & $-2.16$ & $-1.44$ \\
DiffPIR                 & $-0.50$ & $-0.25$ & $-0.17$ & $+0.11$ & $+0.05$ & $+0.04$ & $+0.39$ & $+0.20$ & $+0.13$ & $+0.38$ & $+0.19$ & $+0.13$ \\
\bottomrule
\end{tabular}
}
\par\vspace{2pt}
\parbox{\columnwidth}{%
\centering\footnotesize
\cheng{Rand.: randomization; MB: median blur; BD: bit-depth reduction. Adversarial training and contrastive training use APGD as the training attack.}
}
\end{table}

\begin{wrapfigure}{r}{0.42\textwidth}
\vspace{-2em}
\centering
\begin{tikzpicture}
\def\R{1.9}
\foreach \r in {0.2,0.4,0.6,0.8} {
  \draw[gray!25] (90:\R*\r) -- (30:\R*\r) -- (-30:\R*\r) --
    (-90:\R*\r) -- (-150:\R*\r) -- (150:\R*\r) -- cycle;
}
\draw[gray!70] (90:\R) -- (30:\R) -- (-30:\R) --
  (-90:\R) -- (-150:\R) -- (150:\R) -- cycle;
\foreach \a/\lab in {
  90/{\shortstack{Matched attack}},
  30/{\shortstack{Cross-\\digital}},
  -30/{\shortstack{Cross-\\physical}},
  -90/{Weather},
  -150/{\shortstack{Clean\\acc.}},
  150/{\shortstack{Low\\cost}}
} {
  \draw[gray!45] (0,0) -- (\a:\R);
  \node[font=\scriptsize, align=center] at (\a:\R+0.55) {\lab};
}
\foreach \r in {0.2,0.6,1.0} {
  \node[font=\tiny, text=gray!60, anchor=west] at (92:\R*\r) {\r};
}

\draw[thick, color=cDigA, fill=cDigA, fill opacity=0.14]
  (90:\R*0.92) -- (30:\R*0.65) -- (-30:\R*0.30) --
  (-90:\R*0.45) -- (-150:\R*0.85) -- (150:\R*0.70) -- cycle;
\foreach \a/\v in {90/0.92,30/0.65,-30/0.30,-90/0.45,-150/0.85,150/0.70}
  \filldraw[color=cDigA, fill=white] (\a:\R*\v) circle (1.3pt);

\draw[thick, color=cPhys, fill=cPhys, fill opacity=0.14]
  (90:\R*0.40) -- (30:\R*0.55) -- (-30:\R*0.30) --
  (-90:\R*0.30) -- (-150:\R*0.70) -- (150:\R*0.95) -- cycle;
\foreach \a/\v in {90/0.40,30/0.55,-30/0.30,-90/0.30,-150/0.70,150/0.95}
  \node[draw=cPhys, fill=white, inner sep=1.2pt] at (\a:\R*\v) {};

\draw[thick, color=cDigB, fill=cDigB, fill opacity=0.14]
  (90:\R*0.93) -- (30:\R*0.78) -- (-30:\R*0.40) --
  (-90:\R*0.55) -- (-150:\R*0.88) -- (150:\R*0.65) -- cycle;
\foreach \a/\v in {90/0.93,30/0.78,-30/0.40,-90/0.55,-150/0.88,150/0.65}
  \node[regular polygon, regular polygon sides=3, draw=cDigB, fill=white,
    inner sep=1.0pt] at (\a:\R*\v) {};

\draw[thick, color=cAlt, fill=cAlt, fill opacity=0.14]
  (90:\R*0.55) -- (30:\R*0.50) -- (-30:\R*0.35) --
  (-90:\R*0.40) -- (-150:\R*0.75) -- (150:\R*0.25) -- cycle;
\foreach \a/\v in {90/0.55,30/0.50,-30/0.35,-90/0.40,-150/0.75,150/0.25}
  \node[diamond, draw=cAlt, fill=white, inner sep=1.1pt] at (\a:\R*\v) {};

% legend, 2 x 2
\draw[gray!70, fill=white] (-2.6,-3.50) rectangle (2.6,-2.80);
\draw[thick, cDigA] (-2.45,-3.00) -- (-2.05,-3.00);
\filldraw[draw=cDigA, fill=white] (-2.25,-3.00) circle (1.3pt);
\node[font=\scriptsize, anchor=west] at (-2.0,-3.00) {Adv. training};
\draw[thick, cPhys] (0.15,-3.00) -- (0.55,-3.00);
\node[draw=cPhys, fill=white, inner sep=1.2pt] at (0.35,-3.00) {};
\node[font=\scriptsize, anchor=west] at (0.6,-3.00) {Preprocessing};
\draw[thick, cDigB] (-2.45,-3.30) -- (-2.05,-3.30);
\node[regular polygon, regular polygon sides=3, draw=cDigB, fill=white,
  inner sep=1.0pt] at (-2.25,-3.30) {};
\node[font=\scriptsize, anchor=west] at (-2.0,-3.30) {SCL contrastive};
\draw[thick, cAlt] (0.15,-3.30) -- (0.55,-3.30);
\node[diamond, draw=cAlt, fill=white, inner sep=1.1pt] at (0.35,-3.30) {};
\node[font=\scriptsize, anchor=west] at (0.6,-3.30) {DiffPIR};
\end{tikzpicture}
\caption{Normalized trade-off profile of the four defense families. Each axis is normalized to $[0,1]$ within the four families; larger is better (cost is inverted).}
\label{fig:rq3_radar}
\Description{Normalized radar chart comparing four defense families on six axes; adversarial training and contrastive training score highest on matched and cross-digital, while preprocessing is strongest on low cost.}
\vspace{-1.5em}
\end{wrapfigure}
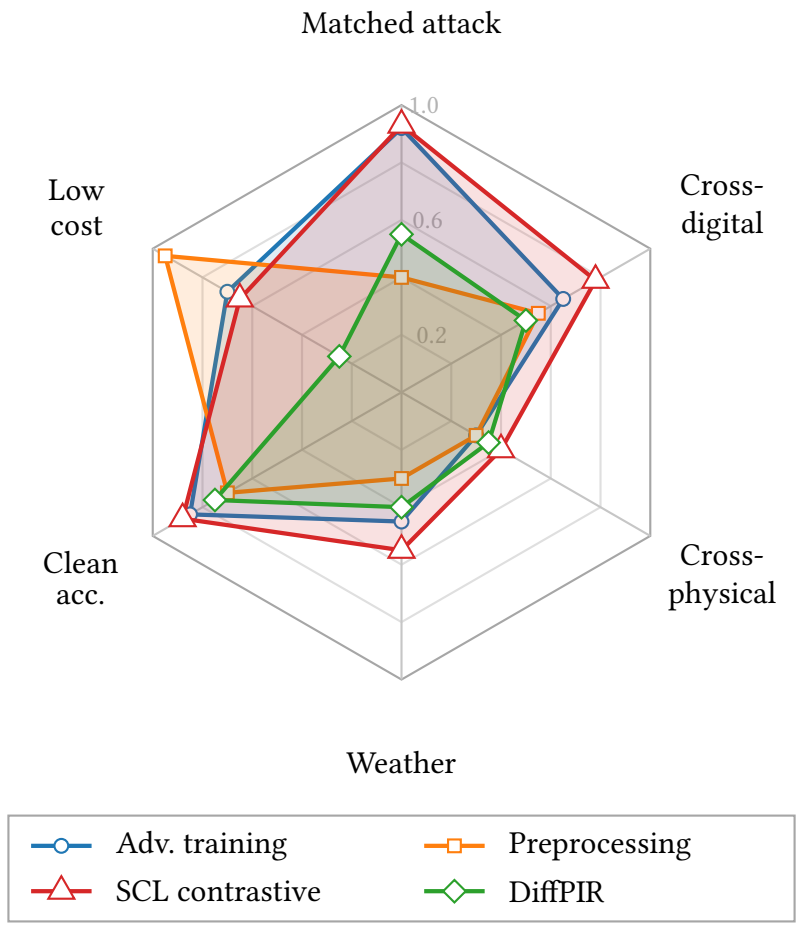

\subsubsection{Cross-defense synthesis}
\label{sec:rq3_synth}

Fig.~\ref{fig:rq3_radar} visualizes the four defense families using a prespecified normalized synthesis rather than an additional benchmark score. The purpose of the radar chart is to make the trade-offs visible, not to rank defenses or collapse incompatible threat families into a single quantitative score. The axis definitions, normalization rule, and source tables are reported in Appendix~\ref{app:radar_construction}. Runtime cost is included only as an ordinal deployment proxy because the experiments measure accuracy and error, not wall-clock latency.

\textbf{Synthesis.}
\cheng{These results answer RQ3 by characterizing defense performance across the evaluated training, attack, and environment combinations under the non-adaptive protocol.}
\cheng{(P1) Adversarial training configurations have high scores in several cells where training and evaluation attacks match, and supervised contrastive training improves transfer among digital attacks in several evaluated cells.}
\cheng{The preprocessing and restoration results additionally report distance bias and lane error after the input transformation.}
(P2) Cross-family transfer remains incomplete. Digital robustness does not reliably transfer to physical RP2, CAP, or DRP settings, and APGD-trained contrastive models still under-perform RP2-trained models when evaluated against RP2.
\cheng{(P3) Defense rankings vary with weather in the evaluated cells.}
\cheng{The tables for individual weather conditions report these changes for each task and attack.}

\cheng{The observed variation motivates comparing defense configurations under the attack and environment conditions relevant to a particular perception task.}
\cheng{Diagnostics by range and prediction point provide the corresponding error profiles for subsequent monitoring and controller studies.}

% =====================================================================
\section{Discussion and Cyber-Physical Implications}
\label{sec:discussion}

\textbf{\cheng{Implications for perception interfaces.}}
\cheng{The findings link defense comparisons to the conditions under which residual perception errors arise and to the role of each output in planning and control.}
\cheng{Traffic-sign misses, signed distance deviations from clean predictions, and lane errors at individual prediction points describe distinct aspects of a perception interface.
Interpreting these quantities requires vehicle-state and controller assumptions, including response time, braking capability, and lateral dynamics~\cite{shalev2017rss,sato2022drivingmetric}.
The headway analysis in Section~\ref{sec:rq3_headway} gives signed distance deviations a physical interpretation under a reference spacing policy.
Under the assumptions of Eq.~\eqref{eq:headway_shift}, positive bias shortens the equivalent steady-state headway, while negative bias lengthens it.
Constructing an interface contract additionally requires controller-specific error bounds and characterization of error distributions and temporal persistence.}

\textbf{\cheng{Defense selection across attacks and environments.}}
\cheng{Defense comparisons should retain the capabilities and constraints of each attack.
APGD probes sensitivity to bounded pixel perturbations, whereas RP2, CAP, and DRP specify localized perturbations with scene or viewpoint constraints~\cite{rp2,zhou2025runtime,drp}.}
A model that improves under APGD has not necessarily learned invariance to a road patch or sign-surface perturbation.
Conversely, a defense tuned to a physical artifact may not cover an in-vehicle camera-feed compromise.
For autonomous-driving validation, digital robustness and physical realizability should therefore be reported as separate axes, with transfer between them treated as an empirical property rather than an assumption.
\cheng{These attack-specific comparisons should also account for operating conditions.
In the tested CARLA scenarios, fog combined with APGD or CAP produces positive distance-error residuals, whereas backlight produces negative residuals under Eq.~\eqref{eq:nonadditivity}.
A negative residual indicates error below the additive baseline and does not imply a small absolute error or a protective effect.
Together, the cross-attack and weather-dependent results motivate comparing defenses by their matched-attack gains, cross-attack performance, clean-input behavior, and residual error profiles under the stated non-adaptive protocol.
Changes in signed distance bias after preprocessing or DiffPIR further motivate checking output geometry in addition to aggregate metrics.
Beyond these error profiles, deployment decisions require measurements of inference latency; the runtime-cost comparison here is only an ordinal proxy.}

\textbf{\cheng{Applying the evaluation principles.}}
\cheng{The three principles in Section~\ref{sec:metrics} can also guide evaluation of other perception outputs.
For example, monocular depth estimation would require selecting a depth-error metric, conditioning on reference depth or spatial region, and comparing clean and perturbed results under specified attack, defense, and environment conditions.}

\textbf{Toward closed-loop validation.}
\cheng{The reported profiles identify candidate conditions for replay with a specified controller.}
Short-range distance errors should be evaluated against time-to-collision and braking-margin sensitivity.
\cheng{Lane errors at farther prediction points} should be evaluated against lane-departure margin and lateral-control feasibility.
Sign-detection failures should be evaluated by critical-class miss rate and by the planner rules that depend on the missed sign.
\cheng{To connect such validation with monitoring and mitigation, related work on medical CPS provides examples of using closed-loop fault-injection traces to inform temporal-logic monitors~\cite{zhou2021data,zhou2023hybrid} and combining knowledge and data for hazard mitigation~\cite{zhou2025knowsafe}.
For the perception tasks considered here, a similar process would require replaying temporally coherent error traces, measuring controller responses, and calibrating monitoring thresholds and fallback actions against those responses.
Such validation would connect the residual perception errors characterized here to controller-specific operating limits and mitigation requirements.}

% =====================================================================
\section{Threats to Validity}
\label{sec:tov}

\textbf{Construct validity.}
\cheng{The reported quantities measure prediction accuracy and conditional perception error.}
\cheng{Their relationship to controller behavior depends on the selected vehicle states, controller dynamics, and decision rules.}
\cheng{Closed-loop studies in CARLA and on vehicles can quantify the relationship between the measured errors and driving outcomes for a specified controller.}

\textbf{Internal validity.} Where multiple seeds are used we report means. Where single runs are used (some compute-heavy retraining cells and regression cells), we report point estimates and interpret them descriptively rather than as statistically significant estimates. Hyperparameter sensitivity for attacks (in particular $\varepsilon$, step count, restart count, and patch size) and for defenses (kernel size, bit count, randomization parameters, contrastive temperature, DiffPIR steps) is non-trivial. We report the chosen settings in Appendix~\ref{app:hyperparams} and acknowledge that other reasonable settings could shift absolute numbers.

\textbf{External validity.} \cheng{The main attack and defense evaluation covers YOLOv8n, Faster R-CNN, and Supercombo across GTSRB, GTSDB, Comma2k19, and CARLA. The additional comparison of YOLOv8n, YOLOv8s, YOLOv8m, and YOLOv8l examines model-size effects on GTSDB under the evaluated attacks.} GTSRB is a sign-centric diagnostic setting, whereas GTSDB is a full-frame detection setting, so their comparison should not be read as a controlled domain-shift estimate. Other detectors, multi-task driving models, sensor types, road environments, and simulator configurations may produce different absolute numbers. The CARLA weather scenarios narrow but do not close the sim-to-real gap.

\textbf{Conclusion validity.} The attack suite spans three families but does not exhaust the threat space, and APGD, RP2, CAP, and DRP are evaluated under specific budgets and optimization settings rather than as exhaustive worst-case attacks. We do not include fully adaptive defense-aware attacks that co-optimize through every preprocessing or restoration operator. Some apparent preprocessing or diffusion robustness may therefore reflect threat-model mismatch rather than mechanism-level robustness.

% =====================================================================
\section{Conclusion}
\label{sec:conclusion}

\cheng{We evaluated the robustness of camera perception for traffic-sign detection, lead-vehicle distance estimation, and lane-line prediction using shared evaluation principles and task-specific diagnostics.
Under the evaluated budgets and non-adaptive defense protocol, detection degradation differed between sign-centric and full-scene settings, distance deviations were largest at short reference ranges, and lane errors increased toward farther prediction points.
Weather--attack combinations produced non-additive distance deviations, and defense gains depended on training and evaluation conditions, with preprocessing and restoration sometimes introducing systematic shifts relative to clean distance predictions.
Under the assumptions of a reference spacing policy, an analytical mapping further expresses signed distance deviations as equivalent steady-state headway shifts.
Together, these findings show why aggregate performance should be interpreted alongside the magnitude, direction, and operating context of residual perception errors, providing an empirical basis for defense selection and the design of subsequent closed-loop controller validation.}

\bibliographystyle{ACM-Reference-Format}
\bibliography{reference}

% =====================================================================
\appendix

\section{Hyperparameters and Reproducibility Details}
\label{app:hyperparams}

This appendix lists the per-attack and per-defense hyperparameters used in the experiments. All pixel-space budgets are reported on the $[0,255]$ scale and converted to $[0,1]$ at runtime. Hardware and seed information is given at the end of the appendix.

\begin{table}[h]
\centering
\caption{Per-attack hyperparameters.}
\label{tab:app_attack_hyper}
\small
\setlength{\tabcolsep}{4pt}
\begin{tabular}{@{}llp{8.5cm}@{}}
\toprule
\textbf{Attack} & \textbf{Family} & \textbf{Hyperparameters} \\
\midrule
Gaussian noise   & Stochastic     & $\sigma = 8$ (pixel units), zero mean, i.i.d. per pixel and per frame \\
FGSM             & Digital white-box (WB)     & $\varepsilon = 8$ (pixel), single step, sign of input gradient with respect to task loss \\
APGD         & Digital WB     & $\varepsilon = 8$ (pixel), $T = 5$ steps, adaptive step size, DLR loss option enabled\\
RP2              & Physical (sign) & Mask is the full sign face. Transformations $T$ are rotation $\pm 15^{\circ}$, scale $\in [0.7,1.2]$, brightness $\pm 0.2$. $\lambda = 0.01$, 10 iterations, printable-color projection \\
CAP       & Physical (semantic) & Mask is the vehicle and road semantic regions detected per frame. 5 iterations per video segment \\
DRP              & Physical (road) & Bird's-eye-view (BEV) patch size is $5 \times 3$~m on the road plane, reprojected via vehicle-motion model with constant velocity. 500 iterations, with constraints on color, brightness, and area \\
\bottomrule
\end{tabular}
\end{table}

\begin{table}[h]
\centering
\caption{Per-defense hyperparameters.}
\label{tab:app_defense_hyper}
\small
\setlength{\tabcolsep}{4pt}
\begin{tabular}{@{}llp{8.5cm}@{}}
\toprule
\textbf{Defense} & \textbf{Family} & \textbf{Hyperparameters} \\
\midrule
Median blur               & Preprocessing       & Kernel $k = 3$ ($r=1$), channel-wise \\
Randomization             & Preprocessing       & Random resize ratio $\in [0.85,1.0]$, random pad to original size, single sample per frame \\
Bit-depth reduction       & Preprocessing       & Quantize 8-bit to $b = 4$ bits per channel \\
Adversarial training      & Training            & Inner attack from \{Gaussian, FGSM, APGD, RP2, CAP, DRP\}. Same budget as Table~\ref{tab:app_attack_hyper}. Mini-batches contain a $1{:}1$ ratio of clean and adversarial examples. Fine-tune from clean checkpoint for 10 epochs \\
SCL contrastive           & Training            & $\alpha = 1.0$, $\beta = 1.0$, $\lambda = 0.5$, temperature $\tau = 0.1$, projection-head dimension 128. Same inner-attack as adversarial training \\
DiffPIR                   & Restoration         & Pretrained unconditional denoising diffusion probabilistic model (DDPM), $T = 100$ diffusion steps, $\rho_t$ schedule from~\cite{zhu2023denoising_diffpir}, $\zeta = 0.3$ \\
\bottomrule
\end{tabular}
\end{table}

\textbf{Hardware and seeds.} Experiments were run on NVIDIA A100, RTX 3070, and RTX 4090 graphics processing units (GPUs). Detection results report the mean over three seeds where compute permitted, and a single-run point estimate for the largest matched-defense by attack cells. Regression results are computed once per cell on the held-out test split.

% =====================================================================
\section{Adversarial-Training Detail Tables}
\label{app:adv_training_tables}

This appendix contains the per-cell tables for adversarial training on the regression tasks, supporting the matched-versus-cross pattern reported in Section~\ref{sec:rq3_at} of the main text. Table~\ref{tab:app_adv_training_distance} reports range-binned and weather-conditioned distance errors. The four column blocks correspond to the four training-time attacks, and within each block the columns are evaluation attacks. The top half shows that APGD training produces the most balanced cross-attack performance across distance bins, while Gaussian training transfers poorly. The bottom half shows that under fog and night the residual error remains substantial even under matched optimization-based training. Table~\ref{tab:app_adv_training_lane_carla} reports the corresponding lane-line lateral MAE on CARLA, which confirms that DRP-matched training is necessary to recover physical-patch robustness on lane prediction, while digital training does not transfer to physical patches under fog or night.

\begin{table}[h]
\centering
\caption{Distance error (m) after adversarial training on Comma2k19 and CARLA. The four column blocks correspond to four training-time attacks. Within each block, columns are evaluation attacks.}
\label{tab:app_adv_training_distance}
\scriptsize
\setlength{\tabcolsep}{2.5pt}
\renewcommand{\arraystretch}{0.9}
\resizebox{\textwidth}{!}{%
\begin{tabular}{@{}ll*{16}{c}@{}}
\toprule
\textbf{Dataset} & \textbf{Condition} &
\multicolumn{4}{c}{\textbf{Train: Gaussian}} &
\multicolumn{4}{c}{\textbf{Train: FGSM}} &
\multicolumn{4}{c}{\textbf{Train: APGD}} &
\multicolumn{4}{c}{\textbf{Train: CAP}} \\
\cmidrule(lr){3-6}\cmidrule(lr){7-10}\cmidrule(lr){11-14}\cmidrule(l){15-18}
& &
Gau. & FGSM & APGD & CAP &
Gau. & FGSM & APGD & CAP &
Gau. & FGSM & APGD & CAP &
Gau. & FGSM & APGD & CAP \\
\midrule
\multirow{4}{*}{Range (m)}
& [0,20]   & 1.02 & 4.21 & 7.43 & 5.90 & -0.06 & 5.59 & 16.83 & 12.51 & -0.09 & 2.92 & 7.46 & 6.50 & 0.18 & 3.31 & 7.78 & 6.20 \\
& [20,40]  & 1.46 & 3.86 & 6.83 & 5.69 & -0.08 & 2.17 & 4.38 & 3.50 & 0.01 & 1.73 & 3.62 & 2.99 & 0.53 & 3.04 & 5.24 & 4.33 \\
& [40,60]  & 1.15 & 3.11 & 4.94 & 3.96 & -0.05 & 1.45 & 2.77 & 2.24 & 0.10 & 1.76 & 2.91 & 2.34 & -0.02 & 1.91 & 3.19 & 2.59 \\
& [60,80]  & -0.62 & 0.31 & 7.01 & 0.80 & -0.20 & 0.17 & 3.97 & 2.08 & 0.05 & 1.87 & 3.17 & 2.50 & -1.43 & -1.43 & 5.10 & -3.22 \\
\midrule
\multirow{4}{*}{CARLA weather}
& Normal     & 2.00 & 8.86 & 12.84 & 13.84 & 0.33 & 1.86 & 3.74 & 4.23 & 0.28 & 1.39 & 2.54 & 2.92 & 0.17 & 0.74 & 1.79 & 2.01 \\
& Backlight  & 39.35 & 39.20 & 41.12 & 39.85 & 5.71 & 5.46 & 6.21 & 6.41 & 6.11 & 6.01 & 5.88 & 5.95 & 7.27 & 6.89 & 7.43 & 7.35 \\
& Fog        & 45.10 & 44.38 & 44.83 & 44.95 & 11.24 & 9.94 & 9.85 & 10.68 & 11.95 & 11.30 & 12.25 & 11.75 & 11.98 & 11.39 & 10.92 & 11.10 \\
& Night      & 59.71 & 58.02 & 55.91 & 55.18 & 7.69 & 8.59 & 8.01 & 8.37 & 7.41 & 7.88 & 8.98 & 9.46 & 10.45 & 10.87 & 11.59 & 11.52 \\
\bottomrule
\end{tabular}
}
\end{table}

\begin{table}[h]
\centering
\caption{Transposed lane-line lateral MAE (m) after adversarial training on CARLA. Columns are grouped by training method and weather; rows correspond to evaluation perturbation type.}
\label{tab:app_adv_training_lane_carla}
\small
\setlength{\tabcolsep}{3pt}
\resizebox{\textwidth}{!}{%
\begin{tabular}{@{}lrrrrrrrrrrrrrrrrrrrr@{}}
\toprule
\textbf{Eval.}
& \multicolumn{5}{c}{\textbf{Gaussian Train}}
& \multicolumn{5}{c}{\textbf{FGSM Train}}
& \multicolumn{5}{c}{\textbf{APGD Train}}
& \multicolumn{5}{c}{\textbf{DRP Train}} \\
\cmidrule(lr){2-6}
\cmidrule(lr){7-11}
\cmidrule(lr){12-16}
\cmidrule(l){17-21}
& \textbf{Normal} & \textbf{Night} & \textbf{Backlight} & \textbf{Fog} & \textbf{Rain}
& \textbf{Normal} & \textbf{Night} & \textbf{Backlight} & \textbf{Fog} & \textbf{Rain}
& \textbf{Normal} & \textbf{Night} & \textbf{Backlight} & \textbf{Fog} & \textbf{Rain}
& \textbf{Normal} & \textbf{Night} & \textbf{Backlight} & \textbf{Fog} & \textbf{Rain} \\
\midrule
\textbf{Clean}
& - & 1.36 & 0.41 & 5.67 & 1.76
& - & 0.89 & 0.48 & 1.21 & 0.49
& - & 1.15 & 0.50 & 1.17 & 0.68
& - & 1.92 & 0.90 & 1.99 & 1.30 \\

\textbf{Gaussian}
& 0.09 & 1.50 & 0.43 & 5.97 & 1.73
& 0.18 & 1.11 & 0.56 & 1.10 & 0.48
& 0.19 & 1.03 & 0.54 & 1.12 & 0.68
& 0.23 & 2.28 & 0.93 & 3.16 & 1.44 \\

\textbf{FGSM}
& 0.26 & 1.55 & 0.47 & 6.18 & 1.88
& 0.77 & 1.33 & 0.89 & 0.76 & 0.54
& 0.44 & 0.95 & 0.65 & 0.87 & 0.79
& 0.61 & 2.10 & 0.88 & 3.00 & 1.43 \\

\textbf{APGD}
& 0.15 & 1.29 & 0.42 & 5.72 & 1.67
& 0.39 & 1.07 & 0.65 & 1.05 & 0.49
& 0.30 & 0.96 & 0.56 & 1.15 & 0.63
& 0.34 & 2.08 & 0.88 & 2.62 & 1.39 \\

\textbf{DRP}
& 0.40 & 1.15 & 0.54 & 4.23 & 1.88
& 1.10 & 0.93 & 1.57 & 0.87 & 1.18
& 0.59 & 0.90 & 0.74 & 0.78 & 0.73
& 1.53 & 1.96 & 1.60 & 2.27 & 1.83 \\
\bottomrule
\end{tabular}%
}
\end{table}

% =====================================================================
\section{Defense-by-Weather Detail Tables}
\label{app:weather_tables}

This appendix contains the per-cell tables for preprocessing, diffusion restoration, and supervised contrastive training across CARLA weather conditions, supporting Sections~\ref{sec:rq3_pp}, \ref{sec:rq3_diff}, and \ref{sec:rq3_scl} in the main text. The tables are presented in the order they are referenced.

\textbf{Preprocessing under weather.} Tables~\ref{tab:app_imgproc_distance_weather} and~\ref{tab:app_imgproc_lane_weather} extend the preprocessing results in Section~\ref{sec:rq3_pp} to CARLA weather. Fog produces the largest distance and lane-line errors across all preprocessing operators, which confirms that signal-level filtering does not address weather-induced degradation. Randomization fails uniformly across weather and roughly doubles the lateral error of bit-depth and median blur on lane prediction.

\begin{table}[h]
\centering
\caption{Distance error (m) under preprocessing across CARLA weather and attack. Fog produces the largest residuals across all preprocessing operators, and randomization fails uniformly across weather conditions.}
\label{tab:app_imgproc_distance_weather}
\small
\begin{tabular}{@{}llrrrrr@{}}
\toprule
\textbf{Processing} & \textbf{Attack} & \textbf{Normal} & \textbf{Night} & \textbf{Backlight} & \textbf{Fog} & \textbf{Rain} \\
\midrule
\multirow{4}{*}{Bit depth}
& Gaussian & 4.16  & 10.99 & 14.45 & 50.05 & 15.75 \\
& FGSM     & 6.76  & 11.00 & 14.25 & 59.34 & 14.44 \\
& APGD & 10.29 & 14.17 & 15.63 & 65.60 & 18.64 \\
& CAP      & 10.90 & 16.32 & 16.03 & 67.52 & 18.86 \\
\midrule
\multirow{4}{*}{Median blur}
& Gaussian & 1.41  & 13.01 & 11.20 & 11.58 & 13.96 \\
& FGSM     & 5.68  & 10.58 & 12.31 & 20.63 & 14.11 \\
& APGD & 9.80  & 11.47 & 14.21 & 38.84 & 17.01 \\
& CAP      & 10.69 & 12.37 & 14.25 & 41.07 & 17.31 \\
\midrule
\multirow{4}{*}{Randomization}
& Gaussian & 56.22 & 65.67 & 81.98 & 67.27 & 72.61 \\
& APGD & 56.17 & 68.02 & 76.75 & 64.90 & 81.59 \\
& FGSM     & 53.69 & 65.38 & 76.10 & 65.23 & 77.25 \\
& CAP      & 51.58 & 68.16 & 82.44 & 64.42 & 73.15 \\
\bottomrule
\end{tabular}
\end{table}

\begin{table}[h]
\centering
\caption{Lane-line lateral MAE (m) under preprocessing across CARLA weather and attack. Randomization roughly doubles the lateral error of bit-depth and median blur across all weather conditions, with fog and DRP producing the worst combinations.}
\label{tab:app_imgproc_lane_weather}
\small
\begin{tabular}{@{}llrrrrr@{}}
\toprule
\textbf{Processing} & \textbf{Attack} & \textbf{Normal} & \textbf{Night} & \textbf{Backlight} & \textbf{Fog} & \textbf{Rain} \\
\midrule
\multirow{4}{*}{Bit depth}
& Gaussian & 0.17 & 0.69 & 0.46 & 1.21 & 0.70 \\
& FGSM     & 0.58 & 0.89 & 0.47 & 2.34 & 0.84 \\
& APGD & 0.73 & 1.25 & 0.69 & 1.94 & 0.85 \\
& DRP      & 0.69 & 1.15 & 0.77 & 2.34 & 1.75 \\
\midrule
\multirow{4}{*}{Median blur}
& Gaussian & 0.13 & 0.71 & 0.49 & 1.22 & 0.60 \\
& FGSM     & 0.50 & 0.85 & 0.43 & 1.52 & 0.73 \\
& APGD & 0.67 & 1.17 & 0.64 & 1.72 & 0.81 \\
& DRP      & 0.75 & 1.12 & 0.79 & 2.28 & 1.52 \\
\midrule
\multirow{4}{*}{Randomization}
& Gaussian & 1.04 & 2.14 & 1.69 & 2.82 & 1.63 \\
& FGSM     & 1.34 & 2.11 & 2.11 & 3.52 & 2.22 \\
& APGD & 1.22 & 1.58 & 1.61 & 2.67 & 1.73 \\
& DRP      & 1.74 & 2.66 & 2.04 & 3.56 & 2.54 \\
\bottomrule
\end{tabular}
\end{table}

\textbf{DiffPIR under weather.} Tables~\ref{tab:app_diffpir_distance_weather} and~\ref{tab:app_diffpir_lane_weather} extend the DiffPIR results in Section~\ref{sec:rq3_diff} to CARLA weather. The fog combined with strong-attack cell remains the worst on both regression tasks even after restoration, and the fog combined with DRP cell on lane prediction reaches 8.35~m, which exceeds the no-defense baseline.

\begin{table}[h]
\centering
\caption{Distance error (m) after DiffPIR restoration across CARLA weather. Fog combined with strong attacks remains the worst cell, with errors above 44~m even after restoration.}
\label{tab:app_diffpir_distance_weather}
\small
\begin{tabular}{@{}lrrrrr@{}}
\toprule
\textbf{Attack} & \textbf{Normal} & \textbf{Night} & \textbf{Backlight} & \textbf{Fog} & \textbf{Rain} \\
\midrule
Gaussian & 5.13 & 22.05 & 17.94 & 35.90 & 21.71 \\
FGSM     & 6.09 & 24.50 & 18.19 & 37.15 & 24.01 \\
APGD & 7.74 & 29.83 & 19.14 & 44.49 & 28.75 \\
CAP      & 8.46 & 29.71 & 19.40 & 45.11 & 27.14 \\
\bottomrule
\end{tabular}
\end{table}

\begin{table}[h]
\centering
\caption{Lane-line lateral MAE (m) after DiffPIR restoration across CARLA weather. Fog combined with DRP after restoration reaches 8.35~m, which exceeds the no-defense baseline of 2.25~m.}
\label{tab:app_diffpir_lane_weather}
\small
\begin{tabular}{@{}lrrrrr@{}}
\toprule
\textbf{Weather} & \textbf{Clean} & \textbf{Gaussian} & \textbf{FGSM} & \textbf{APGD} & \textbf{DRP} \\
\midrule
Normal    & - & 0.45 & 1.65 & 1.29 & 2.00 \\
Night     & 2.70 & 2.87 & 2.14 & 1.79 & 3.81 \\
Backlight & 1.86 & 2.00 & 1.39 & 1.22 & 2.38 \\
Fog       & 4.40 & 4.37 & 3.59 & 3.57 & 8.35 \\
Rain      & 2.46 & 2.58 & 2.22 & 1.69 & 3.16 \\
\bottomrule
\end{tabular}
\end{table}

\textbf{Supervised contrastive under weather.} Tables~\ref{tab:app_contrastive_distance_carla} and~\ref{tab:app_contrastive_lane_carla} extend the supervised adversarial contrastive results in Section~\ref{sec:rq3_scl} to CARLA weather. APGD-positive and CAP-positive training produce the smallest residuals across weather on distance regression, while Gaussian-positive training transfers poorly under fog. On lane prediction, DRP-positive training is required to suppress road-patch lateral error, mirroring the adversarial-training result.

\begin{table}[h]
\centering
\caption{Transposed distance error (m) after supervised adversarial contrastive training across CARLA weather. Columns are grouped by training method and weather; rows correspond to evaluation perturbation type.}
\label{tab:app_contrastive_distance_carla}
\small
\setlength{\tabcolsep}{3pt}
\resizebox{\textwidth}{!}{%
\begin{tabular}{@{}lrrrrrrrrrrrrrrrrrrrr@{}}
\toprule
\textbf{Eval.}
& \multicolumn{5}{c}{\textbf{Gaussian Train}}
& \multicolumn{5}{c}{\textbf{FGSM Train}}
& \multicolumn{5}{c}{\textbf{APGD Train}}
& \multicolumn{5}{c}{\textbf{CAP Train}} \\
\cmidrule(lr){2-6}
\cmidrule(lr){7-11}
\cmidrule(lr){12-16}
\cmidrule(l){17-21}
& \textbf{Normal} & \textbf{Night} & \textbf{Backlight} & \textbf{Fog} & \textbf{Rain}
& \textbf{Normal} & \textbf{Night} & \textbf{Backlight} & \textbf{Fog} & \textbf{Rain}
& \textbf{Normal} & \textbf{Night} & \textbf{Backlight} & \textbf{Fog} & \textbf{Rain}
& \textbf{Normal} & \textbf{Night} & \textbf{Backlight} & \textbf{Fog} & \textbf{Rain} \\
\midrule
\textbf{Clean}
& - & 0.65 & 0.63 & 0.60 & 0.62
& - & 0.68 & 0.59 & 0.76 & 0.62
& - & 0.69 & 0.59 & 0.65 & 0.70
& - & 0.70 & 0.64 & 0.67 & 0.67 \\

\textbf{Gaussian}
& 0.73 & 0.79 & 0.64 & 0.58 & 0.60
& 0.63 & 0.83 & 0.60 & 0.71 & 0.59
& 0.55 & 0.64 & 0.61 & 0.67 & 0.68
& 0.61 & 0.65 & 0.62 & 0.73 & 0.65 \\

\textbf{FGSM}
& 0.81 & 1.06 & 0.71 & 1.11 & 0.75
& 0.69 & 0.95 & 0.63 & 0.67 & 0.63
& 0.56 & 0.73 & 0.60 & 0.65 & 0.62
& 0.65 & 0.62 & 0.60 & 0.70 & 0.58 \\

\textbf{APGD}
& 0.97 & 1.51 & 0.85 & 2.06 & 0.99
& 0.77 & 1.36 & 0.79 & 1.25 & 0.76
& 0.61 & 0.86 & 0.62 & 0.76 & 0.63
& 0.74 & 0.71 & 0.57 & 0.81 & 0.62 \\

\textbf{CAP}
& 1.01 & 1.54 & 0.90 & 2.29 & 1.04
& 0.81 & 1.30 & 0.83 & 1.34 & 0.77
& 0.65 & 0.91 & 0.62 & 0.82 & 0.65
& 0.76 & 0.73 & 0.58 & 0.77 & 0.63 \\
\bottomrule
\end{tabular}%
}
\end{table}

\begin{table}[h]
\centering
\caption{Transposed lane-line lateral MAE (m) after supervised adversarial contrastive training across CARLA weather. Columns are grouped by training method and weather; rows correspond to evaluation perturbation type.}
\label{tab:app_contrastive_lane_carla}
\small
\setlength{\tabcolsep}{3pt}
\resizebox{\textwidth}{!}{%
\begin{tabular}{@{}lrrrrrrrrrrrrrrrrrrrr@{}}
\toprule
\textbf{Eval.}
& \multicolumn{5}{c}{\textbf{Gaussian Train}}
& \multicolumn{5}{c}{\textbf{FGSM Train}}
& \multicolumn{5}{c}{\textbf{APGD Train}}
& \multicolumn{5}{c}{\textbf{DRP Train}} \\
\cmidrule(lr){2-6}
\cmidrule(lr){7-11}
\cmidrule(lr){12-16}
\cmidrule(l){17-21}
& \textbf{Normal} & \textbf{Night} & \textbf{Backlight} & \textbf{Fog} & \textbf{Rain}
& \textbf{Normal} & \textbf{Night} & \textbf{Backlight} & \textbf{Fog} & \textbf{Rain}
& \textbf{Normal} & \textbf{Night} & \textbf{Backlight} & \textbf{Fog} & \textbf{Rain}
& \textbf{Normal} & \textbf{Night} & \textbf{Backlight} & \textbf{Fog} & \textbf{Rain} \\
\midrule
\textbf{Clean}
& - & 0.43 & 0.40 & 0.46 & 0.45
& - & 0.51 & 0.41 & 0.53 & 0.46
& - & 0.47 & 0.40 & 0.42 & 0.45
& - & 2.00 & 0.58 & 1.43 & 0.65 \\

\textbf{Gaussian}
& 0.38 & 0.46 & 0.40 & 0.46 & 0.45
& 0.42 & 0.61 & 0.43 & 0.56 & 0.47
& 0.39 & 0.53 & 0.41 & 0.52 & 0.45
& 0.59 & 2.20 & 0.60 & 1.59 & 0.67 \\

\textbf{FGSM}
& 0.59 & 0.85 & 0.67 & 1.57 & 0.96
& 0.41 & 0.50 & 0.42 & 0.52 & 0.48
& 0.41 & 0.59 & 0.45 & 1.08 & 0.59
& 0.67 & 1.06 & 0.66 & 1.49 & 0.95 \\

\textbf{APGD}
& 0.69 & 0.76 & 0.71 & 1.09 & 0.88
& 0.50 & 0.53 & 0.46 & 0.76 & 0.57
& 0.40 & 0.49 & 0.42 & 0.49 & 0.47
& 0.76 & 1.72 & 0.78 & 1.67 & 1.01 \\

\textbf{DRP}
& 1.51 & 2.78 & 1.47 & 3.25 & 2.47
& 0.85 & 2.14 & 0.84 & 2.41 & 1.43
& 1.19 & 2.36 & 1.13 & 2.75 & 1.99
& 0.44 & 0.61 & 0.46 & 0.60 & 0.53 \\
\bottomrule
\end{tabular}%
}
\end{table}

\section{Radar Chart Construction}
\label{app:radar_construction}

This appendix documents the normalized synthesis used for Fig.~\ref{fig:rq3_radar}. The radar chart is a visualization of trade-offs across defense families and is not used as a standalone quantitative benchmark. Table~\ref{tab:radar_axis_definitions} defines each axis and its source. For benefit axes, larger raw values are better. For error and cost axes, the sign is inverted before normalization so that larger radar-axis scores are always better. 
% Each scalar summary $s_k(d)$ for defense family $d$ is normalized across the four defenses by
% \begin{equation}
% \tilde{s}_k(d) =
% \frac{s_k(d)-\min_{d'} s_k(d')}{\max_{d'} s_k(d')-\min_{d'} s_k(d')}.
% \label{eq:radar_norm}
% \end{equation}
When a defense family does not apply to a training-specific cell, the corresponding score is computed from the applicable task cells only and marked by its source in Table~\ref{tab:radar_axis_definitions}. The cost axis is an ordinal deployment proxy rather than measured latency.

\begin{table}[h]
\centering
\caption{Definitions used to construct the normalized radar chart in Fig.~\ref{fig:rq3_radar}.}
\label{tab:radar_axis_definitions}
\small
\setlength{\tabcolsep}{3pt}
\resizebox{\columnwidth}{!}{%
\begin{tabular}{@{}p{2.4cm}p{6.0cm}p{4.9cm}@{}}
\toprule
\textbf{Axis} & \textbf{Scalar summary before normalization} & \textbf{Source} \\
\midrule
Matched attack
& Mean matched train--test performance: diagonal mAP@50 for detection and inverse matched regression error for distance and lane tasks
& Tables~\ref{tab:adv_training_map50}, \ref{tab:contrastive_map50}, \ref{tab:app_adv_training_distance}, \ref{tab:app_adv_training_lane_carla}, \ref{tab:app_contrastive_distance_carla}, \ref{tab:app_contrastive_lane_carla} \\
Cross-digital
& Mean off-diagonal transfer among Gaussian, FGSM, and APGD cells, using mAP@50 for detection and inverse error for regression
& Tables~\ref{tab:adv_training_map50}, \ref{tab:contrastive_map50}, and regression appendix tables \\
Cross-physical
& Performance under RP2, CAP, or DRP when the defense is not explicitly matched to that physical attack
& Tables~\ref{tab:adv_training_map50}, \ref{tab:contrastive_map50}, \ref{tab:app_adv_training_distance}, \ref{tab:app_adv_training_lane_carla} \\
Weather robustness
& Inverse average error across CARLA weather conditions under attack; lower weather-conditioned error gives a larger score
& Tables~\ref{tab:weather_attack_combined}, \ref{tab:app_imgproc_distance_weather}, \ref{tab:app_imgproc_lane_weather}, \ref{tab:app_diffpir_distance_weather}, \ref{tab:app_diffpir_lane_weather}, \ref{tab:app_contrastive_distance_carla}, \ref{tab:app_contrastive_lane_carla} \\
Clean accuracy
& Clean mAP@50 for detection and inverse clean MAE for regression, averaged over applicable tasks
& Table~\ref{tab:objdet_metrics} and clean columns in the regression appendix tables \\
Low cost
& Inverted ordinal runtime-cost proxy: no extra inference cost $>$ lightweight preprocessing $>$ training-only cost $>$ iterative diffusion restoration
& Defense mechanism in Table~\ref{tab:defender_model} \\
\bottomrule
\end{tabular}%
}
\end{table}

\end{document}